\documentclass[11pt]{article}
\usepackage{quietbrand}

\PaperSetup{
  brand={PHILO AI},
  brandcolor={22189C},
  titlefontsize=17,
  titleleading=20,
  abstractbackground=true,
  abstractframe=false,
  projectlinks=false,
  herofigure=false
}

\usepackage{xspace}
\usepackage{needspace}
\usepackage[numbers,sort&compress]{natbib}
\usepackage[shortlabels,inline]{enumitem}
\setlist[itemize]{noitemsep,leftmargin=*,topsep=0em}
\setlist[enumerate]{noitemsep,leftmargin=*,topsep=0em}
\usepackage[capitalize]{cleveref}
\crefname{section}{Sec.}{Secs.}
\Crefname{section}{Section}{Sections}
\Crefname{table}{Table}{Tables}
\crefname{table}{Tab.}{Tabs.}
\makeatletter
\DeclareRobustCommand\onedot{\futurelet\@let@token\@onedot}
\def\@onedot{\ifx\@let@token.\else.\null\fi\xspace}
\def\eg{\emph{e.g}\onedot}
\makeatother

\newcommand{\methodnew}{\mbox{\textsc{DeCoDe}}\xspace}
\newcommand{\methodlong}{\textbf{De}coupling Unpredictable \textbf{Co}ntent from \textbf{D}rift in S\textbf{e}lf-Distillation\xspace}
\newcommand{\anchorname}{\emph{Content-root Anchor}\xspace}
\newcommand{\Anchorname}{Content-root Anchor\xspace}

\usepackage{multirow}
\usepackage{makecell}
\usepackage{tikz}
\usetikzlibrary{arrows.meta,positioning,calc,fit,backgrounds,shapes.geometric,patterns}
\usepackage{fontawesome5}
\usepackage{pgfplots}
\pgfplotsset{compat=1.18}

\newcommand{\seteqrefformat}{\creflabelformat{equation}{##2##1##3}}
\AtEndPreamble{\seteqrefformat}

\newcommand{\bx}{x}
\newcommand{\bz}{z}
\newcommand{\bv}{v}
\newcommand{\beps}{\epsilon}
\newcommand{\hist}{h}
\newcommand{\hclean}{\hist^{\mathcal{C}}}
\newcommand{\hdrift}{\hist^{\mathcal{D}}}
\newcommand{\vT}{\bv^{\mathrm{T}}}
\newcommand{\vB}{\bv^{\mathrm{B}}}
\newcommand{\vS}{\bv_{\theta}}
\newcommand{\vbase}{\bv_{\phi}}
\newcommand{\LP}{\mathcal{P}}
\newcommand{\Loss}{\mathcal{L}}
\newcommand{\E}{\mathbb{E}}

\newcommand{\up}{$\uparrow$}
\newcommand{\down}{$\downarrow$}
\newcommand{\best}[1]{\textbf{#1}}
\newcommand{\second}[1]{\underline{#1}}
\newcommand{\cmark}{\checkmark}
\newcommand{\dashedmidrule}[1]{%
  \noalign{\vskip\aboverulesep}%
  \multispan{#1}\xleaders\hbox to 4pt{\hss\vrule height\lightrulewidth width 2pt\hss}\hfill\cr
  \noalign{\vskip\belowrulesep}}

\usepackage{algorithm}
\usepackage{algpseudocode}

\newlength{\DecodeCaptionWidth}
\makeatletter
\newcommand{\decode@floatfonts}{%
  \renewcommand{\small}{\@setfontsize\small{9}{11}}%
  \renewcommand{\footnotesize}{\@setfontsize\footnotesize{8}{9.5}}%
  \renewcommand{\scriptsize}{\@setfontsize\scriptsize{7}{8}}%
  \renewcommand{\tiny}{\@setfontsize\tiny{5}{6}}}
\newcommand{\decode@tablefonts}{%
  \decode@floatfonts
  \linespread{1}\selectfont
  \renewcommand{\small}{\@setfontsize\small{9.5}{11.5}}%
  \renewcommand{\footnotesize}{\@setfontsize\footnotesize{9}{11}}%
  \renewcommand{\scriptsize}{\@setfontsize\scriptsize{9}{11}}%
  \small}
\let\decode@figure\figure \let\decode@endfigure\endfigure
\newenvironment{decodefigure}[2][tbp]{%
  \decode@figure[#1]\decode@floatfonts
  \renewcommand{\scriptsize}{\@setfontsize\scriptsize{8}{9.5}}%
  \centering\begin{minipage}{#2}%
  \captionsetup{justification=raggedright,singlelinecheck=false,skip=7pt}}
  {\end{minipage}\decode@endfigure}
\newenvironment{decodeinlinefigure}[1]{%
  \begin{minipage}[t]{#1}\vspace{0pt}\decode@floatfonts
  \renewcommand{\scriptsize}{\@setfontsize\scriptsize{8}{9.5}}%
  \centering}
  {\end{minipage}}
\let\decode@table\table \let\decode@endtable\endtable
\expandafter\let\expandafter\decode@widetable\csname table*\endcsname
\expandafter\let\expandafter\decode@endwidetable\csname endtable*\endcsname
\renewenvironment{table}[1][tbp]{\decode@table[#1]\decode@tablefonts\centering\begin{minipage}{0.90\textwidth}}
  {\end{minipage}\decode@endtable}
\renewenvironment{table*}[1][tbp]{\decode@widetable[#1]\decode@tablefonts\centering\begin{minipage}{0.90\textwidth}}
  {\end{minipage}\decode@endwidetable}
\newenvironment{decodetable}[2][tbp]{%
  \decode@table[#1]\decode@tablefonts\centering\begin{minipage}{#2}}
  {\end{minipage}\decode@endtable}
\newenvironment{decodeinlinetable}[1]{%
  \par\addvspace{\intextsep}\noindent
  \begin{minipage}{\linewidth}\centering\decode@tablefonts
  \begin{minipage}{#1}\captionsetup{type=table}}
  {\end{minipage}\end{minipage}\par\addvspace{\intextsep}}
\newenvironment{decodealgorithm}[2][htbp]{%
  \edef\decode@algorithmwidth{\the\dimexpr#2\relax}%
  \let\decode@algmakebox\float@makebox
  \def\float@makebox##1{%
    \hbox to ##1{\hfil\decode@algmakebox{\decode@algorithmwidth}\hfil}}%
  \begin{algorithm}[#1]%
  \setlength{\hsize}{\decode@algorithmwidth}%
  \setlength{\linewidth}{\hsize}}
  {\end{algorithm}}
\AtBeginEnvironment{algorithm}{\decode@floatfonts}
\makeatother
\DeclareCaptionFont{decodecaption}{\fontsize{9}{11}\linespread{1}\selectfont}
\DeclareCaptionBox{decodefullcolumn}{\hbox to #1{#2}}
\titlespacing*{\section}{0pt}{14pt plus 2pt minus 1pt}{6pt plus 1pt minus 1pt}
\titlespacing*{\subsection}{0pt}{10pt plus 2pt minus 1pt}{4pt plus 1pt minus 1pt}
\titlespacing*{\paragraph}{0pt}{10pt plus 1pt minus 1pt}{1em}
\usepackage{adjustbox}
\BeforeBeginEnvironment{tikzpicture}{\begin{adjustbox}{max width=\linewidth}}
\AfterEndEnvironment{tikzpicture}{\end{adjustbox}}

\title{\texorpdfstring{\addfontfeatures{LetterSpace=-1.2}}{}%
  \texorpdfstring{\mbox{\textsc{DeCoDe}}}{DeCoDe}: Decoupling Unpredictable Content from Drift in
  Self-Distillation for Long Autoregressive Video Generation}
\author{\PaperAuthor{Xiaoxi Liang}{1}\PaperAuthorSep\PaperAuthor{Yishan Huang}{2}\PaperAuthorSep\PaperAuthor{Jiasheng Zhang}{1}\PaperAuthorSep\PaperAuthor{Renlong Chen}{1}}
\PaperAffiliation{\textsuperscript{1}Philo AI\quad\textsuperscript{2}University of Hong Kong}
\date{}
\PaperLogo{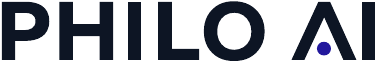}

\begin{document}

\renewenvironment{abstract}{\ignorespaces}{\ignorespacesafterend}
\PaperMakeFrontmatter{\begin{abstract}
Autoregressive (AR) video generation, with its streaming and interactive nature, has become a key building block for world models, game engines, and virtual companions, but suffers from severe drift as errors accumulate over long rollouts.
Recently, methods based on on-policy self-distillation (OPSD) have been introduced to address this problem, as they provide denser supervision over longer windows than Forcing-based methods. However, existing OPSD-based methods either suffer from severe degradation or achieve only limited gains.
In this work, we first find that the drift co-occurs with natural motion, and the resulting unpredictable content degrades the output under the regression loss of OPSD. To this end, we propose DECODE, a novel self-distillation framework that decouples the unpredictable content from the drift on both the data and the training sides. On the data side, we propose \emph{Drift Grafting}, which adds the difference between the student's online rollout and the real video onto the clean history, preserving the real content while carrying the student's own drift.
To further avoid the unpredictable high-frequency details superimposed by grafting, on the training side, we propose \emph{Target Projection Supervision}, which makes the teacher supervise the student only in the low-frequency band. Besides, we introduce a \anchorname to keep the opening clean.
We conduct extensive experiments and demonstrate that DECODE surpasses current state-of-the-art self-distillation methods on VBench-Long and additional drift-sensitive metrics.
\par\vspace{4pt}\noindent\textbf{Project page:} \href{https://shawksliang.github.io/DECODE/}{\nolinkurl{shawksliang.github.io/DECODE}}\\
\textbf{Code:} \href{https://github.com/shawksliang/DECODE}{\nolinkurl{github.com/shawksliang/DECODE}}
\end{abstract}
}
\suppressfloats[t]
\begin{decodefigure}[t]{\textwidth}
  \centering
  \includegraphics[width=0.77\linewidth]{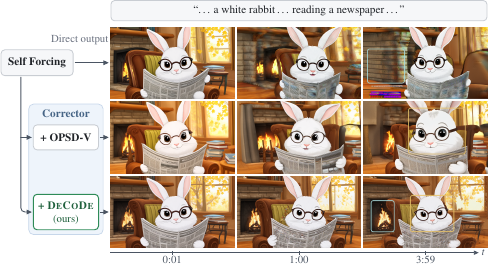}
  \caption{\textbf{A 4-min autoregressive rollout of the base model Self Forcing~\cite{huang2025selfforcing}, the OPSD-V~\cite{liu2026opsdv} and the \methodnew.}
  \methodnew further reduces the drift in the subject (yellow boxes), the background and the image quality (cyan boxes).}
  \label{fig:teaser}
\end{decodefigure}

\let\DecodeDefaultFloatPageFraction\floatpagefraction
\renewcommand{\floatpagefraction}{0.8}

\section{Introduction}
\label{sec:intro}

Autoregressive (AR) video generation has rapidly emerged as a promising paradigm for long video synthesis, whose streaming and interactive nature makes it a key building block for world models~\cite{bruce2024genie}, game engines~\cite{valevski2024gamengen}, and virtual companions~\cite{low2025talkingmachines,chen2025midas,huang2025liveavatar}.
This paradigm typically distills an offline bidirectional video diffusion teacher into a causal few-step student that generates videos chunk by chunk~\cite{yin2025causvid,huang2025selfforcing}.
However, current AR video generation methods still suffer from severe \emph{drift}~\cite{liu2025rollingforcing,yang2025longlive,wang2026cleanforcing} as errors accumulate over the rollout, which significantly limits their applicability. A series of Forcing-based methods have been proposed to mitigate this drift.
Self-Forcing++~\cite{cui2025selfforcingpp} and LongLive~\cite{yang2025longlive} make the teacher supervise segments of long self-rollouts, and the SGF series~\cite{zhuang2026sgf,su2026sgfplus} explicitly trains how the history is written into the KV cache.
Despite remarkable progress, these methods require costly retraining of the generator, and their score-matching signal~\cite{yin2024dmd,yin2024dmd2} is confined to short windows, as it comes from a bidirectional teacher trained on short clips.

To break the ceiling of short-clip supervision, an intuitive idea is to introduce on-policy self-distillation (OPSD) from large language models~\cite{zhao2026opsd,shenfeld2026sdft}.
For drift in AR video generation, this means granting one copy of the model a \emph{privileged} clean history, so that it provides dense supervision for the student that reads its own drifted history, as recently explored by OPSD-V~\cite{liu2026opsdv} and Clean Forcing~\cite{wang2026cleanforcing}.
Such a post-training paradigm not only provides denser supervision at a lower cost, but can also be applied on top of the base models for complementary gains.
However, directly applying OPSD to video leads to severe degradation on few-step students~\cite{wang2026cleanforcing}.
In contrast, OPSD-V~\cite{liu2026opsdv} narrows the history gap by sharing the student's latest chunk with the teacher, but yields only limited gains.
What holds OPSD back on video remains unclear.

To answer this question, we first investigate how the clean history differs from the drifted one and how different histories affect the generation of subsequent chunks.
We find that the drift co-occurs with natural content change.
In this case, since the next chunk is predominantly determined by the most recent history~\cite{gu2025far,yang2025longlive,ji2026forcingkv}, the content of the teacher's target cannot be directly predicted by the student, and plain MSE supervision without any treatment leads to degradation.
As OPSD-V~\cite{liu2026opsdv} replaces the most recent history of the teacher with that of the student, it avoids the degradation caused by unpredictable content but also introduces substantial drift into the teacher, thus leading to a suboptimal result.

Hence, we argue that fully unleashing the potential of the denser and lower-cost supervision of OPSD requires decoupling the unpredictable content from the drift.
To this end, we propose \methodlong (\methodnew), a novel self-distillation framework that operates on both the data and the training sides.
On the data side, we first introduce \emph{Drift Grafting}, which grafts the student's drift onto the teacher's content.
Specifically, at each training step, the student rolls out online from the opening of the real video, and the difference between its rollout and the real video at the same moment is scaled and added onto the teacher's clean history.
The resulting student history preserves most of the content of the teacher's history while carrying the student's own drift.
However, since the rollout and the real video follow different motion patterns, the grafted history also carries their unrelated high-frequency textures, making the high-frequency content still unpredictable for the student. 
Therefore, on the training side, we further propose \emph{Target Projection Supervision}, which takes the low-frequency part of the target from the teacher's prediction on the clean history and lets the student keep its own high-frequency details.
Specifically, we also feed the grafted history to the teacher, keep this prediction, and replace only its low-pass filtered component with that of the prediction on the clean history.
Besides, we find that the weights updated for later chunks also degrade the opening, and this degradation propagates to all subsequent chunks.
We thus introduce a novel \anchorname to keep the opening identical to what the base model generates.

We conduct extensive experiments and demonstrate that \methodnew not only outperforms state-of-the-art methods on the most commonly used public benchmark, VBench-Long~\cite{huang2024vbenchpp}, under both the 1-minute and 4-minute settings across different backbones, but also achieves the best results on other drift metrics to which VBench-Long is insensitive.
Additionally, detailed analyses and ablation studies verify the effectiveness of the proposed tailored designs.
The main contributions of our paper are summarized as follows:
\begin{itemize}[leftmargin=*,itemsep=1pt,topsep=2pt]
  \item We reveal that the unpredictable content variation co-occurring with drift limits OPSD for AR video generation, and propose \methodnew, a novel unpredictable-content-decoupled self-distillation framework that addresses it from the two perspectives of data and training.
  \item On the data side, we design \emph{Drift Grafting}, an effective strategy that reconstructs student histories carrying the inherent drift of real rollouts while preserving the teacher's content.
  \item On the training side, we further propose \emph{Target Projection Supervision} to correct the drift without regressing onto the unpredictable high-frequency details, and a \anchorname method to keep the opening clean.
  \item Extensive experiments demonstrate that \methodnew outperforms SOTA self-distillation methods on the public VBench-Long benchmark under multiple settings across different backbones, as well as on more drift-sensitive metrics.
\end{itemize}

\section{Related Work}
\label{sec:related}

\paragraph{Autoregressive video generation.}
Video diffusion models~\cite{peebles2023dit,yang2024cogvideox,kong2024hunyuanvideo,polyak2024moviegen,wan2025} have achieved remarkable generation quality, but they denoise a whole clip with bidirectional attention, which makes it difficult to meet the demand for online and continuous generation.
To achieve streaming, Rolling Diffusion~\cite{ruhe2024rolling} and Diffusion Forcing~\cite{chen2024diffusionforcing} assign different noise levels to different tokens, which enables generating a video chunk by chunk.
Scaling this paradigm up, MAGI-1~\cite{teng2025magi1} and SkyReels-V2~\cite{chen2025skyreelsv2} build large AR models and achieve strong generation quality.
Meanwhile, another line of work pursues cheaper, real-time long streaming generation.
CausVid~\cite{yin2025causvid} distills a 4-step AR student from a bidirectional diffusion teacher with DMD~\cite{yin2024dmd,yin2024dmd2}; Self Forcing~\cite{huang2025selfforcing} further trains the student on its own generated history to mitigate exposure bias; and Causal Forcing~\cite{zhu2026causalforcing} provides a better initialization for the student by training an AR teacher.
However, all these methods suffer from severe drift in long-horizon rollouts~\cite{chen2025skyreelsv2,yang2025longlive,huang2025selfforcing}, which limits their practical use.

\paragraph{Forcing-based training against drift.}
To mitigate the accumulated drift, recent methods attempt to address it within the Forcing training.
Self-Forcing++~\cite{cui2025selfforcingpp} and LongLive~\cite{yang2025longlive} extend training to long self-rollouts, on which the teacher supervises sampled short segments.
Rolling Forcing~\cite{liu2025rollingforcing} denoises each frame jointly with its still-noisy past neighbors, correcting local errors before the frame enters the history.
LongLive-2.0~\cite{chen2026longlive2} instead directly tunes the model on long videos with teacher forcing, addressing the problem before the DMD stage.
SGF~\cite{zhuang2026sgf} learns better KV-cache representations of the history, and SGF+~\cite{su2026sgfplus} further assigns separate parameters to writing the cache to avoid its gradient conflict with denoising.
Despite their effectiveness, these methods retrain the whole generator at a high cost, and the DMD-based ones are still supervised only within short windows, since their target distribution is defined by a bidirectional teacher trained on short clips~\cite{cui2025selfforcingpp,liu2026opsdv}.

\paragraph{Post-training by self-distillation.}
On-policy self-distillation (OPSD) has recently emerged in large language models as an efficient post-training method~\cite{zhao2026opsd,shenfeld2026sdft}, as it avoids the train--inference mismatch of off-policy distillation and provides fine-grained token-level supervision. 
In OPSD, the model supervises itself by additionally conditioning on privileged information~\cite{vapnik2009lupi,lopezpaz2016unifying}, such as a verified reasoning trace, and taking the resulting more accurate token distribution as the target for its own rollouts without such information.
OPSD-V~\cite{liu2026opsdv} and Clean Forcing~\cite{wang2026cleanforcing} first introduce it into AR video generation to address drift, where a teacher with an undrifted history provides dense supervision that the score-matching signal cannot offer and that brings complementary gains on top of existing generators.
However, such a direct application suffers from severe quality degradation on few-step students, as reported in~\cite{wang2026cleanforcing}.
The reason is that the drifted and clean histories also differ in plausible content that the student cannot infer from its own drifted history, so the regression drives it towards blurry, degraded outputs.
OPSD-V~\cite{liu2026opsdv} avoids this degradation by re-denoising the latest chunk of the student as the most recent history of the teacher, thereby aligning the content of the two histories.
Nevertheless, as the next chunk is predominantly determined by the most recent history~\cite{yang2025longlive,cao2026recencyforcing}, this design inevitably transfers most of the student drift to the teacher, resulting in limited improvements.
Therefore, how to fully unleash the potential of self-distillation in AR video generation remains an open question.

\section{Video OPSD Exploration}
\label{sec:analysis}

\subsection{Preliminaries: OPSD for AR video}
\label{sec:prelim}

In AR video generation, a video is divided into latent chunks $\bx^{0:N}$, and each chunk $\bx^{i}$ is generated by denoising Gaussian noise conditioned on the text prompt $c$ and on its history $\hist^{i}$, which consists of all previously generated chunks or a selected subset of them,
\begin{equation}
  \thickmuskip=4mu plus 3mu minus 1.5mu
  p(\bx^{0:N}\mid c)=\prod_{i=0}^{N}p(\bx^{i}\mid\hist^{i},c),
  \;\;
  \hist^{i}\subseteq\{\bx^{0},\dots,\bx^{i-1}\}.
  \label{eq:ar}
\end{equation}
Under flow matching~\cite{lipman2023flowmatching}, the noisy chunk at noise level $t\in[0,1]$ is $\bz^{i}_{t}=(1-t)\,\bx^{i}+t\beps$ with $\beps\sim\mathcal{N}(0,I)$, and the network predicts the velocity $\beps-\bx^{i}$, from which the clean chunk is estimated as
\begin{equation}
  \hat{\bx}^{i}_{t}=\bz^{i}_{t}-t\,\vbase(\bz^{i}_{t},t,\hist^{i},c).
  \label{eq:x0}
\end{equation}
Few-step students~\cite{yin2025causvid,huang2025selfforcing} reduce the number of sampled noise levels by more than $10\times$.
In long rollouts, errors in the generated chunks accumulate in the history and are amplified in later chunks, resulting in drift.

To mitigate this drift, OPSD adopts self-distillation, in which the same model serves as the teacher with a privileged, cleaner history $\hclean$ and as the student with its own drifted history $\hdrift$,
\begin{equation}
  \vS=\vS(\bz_t,t,\hdrift,c),
  \qquad
  \vT=\vbase(\bz_t,t,\hclean,c),
  \label{eq:two_readers}
\end{equation}
and the student is trained with the dense supervision
\begin{equation}
  \Loss_{\mathrm{MSE}}=\big\|\vS-\mathrm{sg}(\vT)\big\|_2^2 ,
  \label{eq:plain_reg}
\end{equation}
where $\theta$ and $\phi$ denote the parameters of the student and the teacher, $\phi$ is usually an exponential moving average of $\theta$~\cite{liu2026opsdv}, and $\mathrm{sg}(\cdot)$ denotes the stop-gradient operation.

As shown in \cref{eq:two_readers}, the teacher and the student receive the same input except for the history, so the success of OPSD depends on what differs between the two histories and what effect this difference has on the prediction of the next chunk.

\begin{decodefigure}[t]{0.96\textwidth}
  \centering
  \input{img/fig2}
  \caption{\textbf{(a)} From the shared opening, the model generates rollouts with different motion patterns under different seeds, yet with similar drift trends.
  \textbf{(b)} Given the same, longer clean earlier history, replacing only the most recent history makes the generated next chunk predominantly follow it in both content and drift, whether or not it is re-denoised as in OPSD-V~\cite{liu2026opsdv}.}
  \label{fig:cooccur}
\end{decodefigure}

\subsection{Analysis of the Impact of Different Histories}
\label{sec:explore}

\paragraph{Drift co-occurs with natural content change.}
\label{sec:blur}

To investigate how $\hclean$ differs from $\hdrift$, we start Self Forcing~\cite{huang2025selfforcing} from the first chunk of each of 100 real videos and roll it out under 4 different noise seeds, so that the rollouts and the real video share the same opening.
As illustrated in \cref{fig:cooccur}(a), the real video and the rollouts under different noise seeds independently exhibit different motion patterns over time, which are diverse yet plausible, whereas the drift in identity and background is similar across seeds.
More quantitative analysis is provided in the supplementary material.

\paragraph{The most recent history predominates in the next chunk.}
\label{sec:probe}
Prior work~\cite{gu2025far,yang2025longlive,ji2026forcingkv} has observed that nearby frames contribute most to predicting the next one.
We further extend this analysis to the setting of OPSD-V~\cite{liu2026opsdv}, in which we replace only the latest chunk of a 10\,s history with its re-denoised drifted counterpart at 30\,s and compare the next chunk with both.
As shown in \cref{fig:cooccur}(b), although the model is given more clean earlier history, the generated chunk predominantly follows the content and drift of the replaced most recent chunk, whether or not this chunk is re-denoised by the teacher with the cleaner history.
This implies that OPSD-V does not fully exploit the potential of OPSD, as it also introduces most of the drift into the teacher.

\paragraph{Regressing onto unpredictable content blurs the output.}
Consequently, when the most recent history in $\hdrift$ follows a different motion pattern from $\hclean$, the student cannot infer the motion pattern of $\hclean$ from its own history, and the plain regression in \cref{eq:plain_reg} is minimized by the conditional mean
\begin{equation}
  \vS^{\star}(\bz_t,t,\hdrift,c)=\E\big[\vT\,\big|\,\bz_t,t,\hdrift,c\big],
  \label{eq:cond_mean}
\end{equation}
which averages the teacher's predictions over all plausible motion patterns and thus blurs the output~\cite{mathieu2016beyondmse,salimans2022progressive}, which is further confirmed by the quantitative, qualitative and ablation experiments in \cref{sec:main_results,sec:ablation}.
Therefore, we argue that the key to fully exploiting OPSD lies in decoupling the unpredictable content from the drift.

\Needspace{4\baselineskip}
\section{Method}
\label{sec:method}

\begin{decodefigure}{\textwidth}
  \centering
  \input{img/fig_pipeline}
  \caption{\textbf{Overview of \methodnew.} At each training step, the student rolls out online with its current weights.
  \emph{Drift Grafting} adds the difference between this rollout and the real video onto the clean history, keeping the real content while carrying the student's drift.
  \emph{Target Projection Supervision} takes only the low-frequency part of the target from the teacher, avoiding supervision on the unpredictable high-frequency details.
  \anchorname is used to keep the opening chunks clean.}
  \label{fig:pipeline}
\end{decodefigure}

\subsection{Overview}
\label{sec:overview}
To decouple the unpredictable content from the drift, we propose \methodnew, a novel self-distillation framework that operates on both the data and the training sides.
As shown in \cref{fig:pipeline}, we first introduce \emph{On-Policy Drift Grafting} in \cref{sec:histories} to rebuild student histories that carry the drift of the student's own online rollouts while preserving the content of the teacher's history.
We then propose \emph{Target Projection Supervision} in \cref{sec:projection}, which takes the low-frequency components of the target from the teacher and the high-frequency components from the model's own prediction, avoiding the blur caused by the unpredictable high-frequency content of the superimposed details.
Finally, we introduce a \anchorname in \cref{sec:anchor} to preserve the quality of the opening chunks.

\subsection{On-Policy Drift Grafting}
\label{sec:histories}
Given the latent chunks $\bar{\bx}^{0:N}$ of a real video, the teacher and the student share its first chunk $\bar{\bx}^{0}$ as a prefix, as in OPSD-V~\cite{liu2026opsdv}.
The teacher reads the following $L$ chunks as the clean history $\hclean=\bar{\bx}^{1:L}$, of the same length as the student history $\hdrift$.
Given an offset $T$, the online student rolls out from $\bar{\bx}^{0}$ to obtain $\tilde{\bx}^{1:T+L}$, and we denote its last $L$ chunks as $\hist^{\mathrm{S}}(T)=\tilde{\bx}^{T+1:T+L}$, where $T$ typically reflects the strength of the drift.
To preserve the content of $\hclean$ while retaining the drift inherent to the student, we graft only the deviation of $\hist^{\mathrm{S}}(T)$ from the real video at the same positions, $\hist^{\mathrm{R}}(T)=\bar{\bx}^{T+1:T+L}$, onto $\hclean$,
\begin{equation}
  \hdrift=\hclean+\lambda\big(\hist^{\mathrm{S}}(T)-\hist^{\mathrm{R}}(T)\big),
  \label{eq:graft}
\end{equation}
where the addition is performed chunk by chunk in the latent space and $\lambda$ controls the strength of the grafted drift.
Although $\hist^{\mathrm{S}}(T)$ and $\hist^{\mathrm{R}}(T)$ are aligned in time, they follow different motion patterns, so the high-frequency part of their deviation is dominated by unrelated textures (\cref{sec:exp_analysis}), making the high-frequency target unpredictable from $\hdrift$.

\subsection{Target Projection Supervision}
\label{sec:projection}

Since the high-frequency target is unpredictable from $\hdrift$, regressing $\vS$ onto $\vT$ with \cref{eq:plain_reg} still averages it out and blurs the output.
On the other hand, error accumulation in long rollouts appears as a pronounced energy drift in the low-frequency bands~\cite{li2026freqforcing}.
This motivates us to take only the low-frequency part of the target from the teacher, and the high-frequency part from the prediction on $\hdrift$ itself.
Specifically, besides $\vT$ predicted on $\hclean$ in \cref{eq:two_readers}, we also feed the grafted history $\hdrift$ with the same noisy chunk $\bz_t$ to the EMA teacher,
\begin{equation}
  \vB=\vbase(\bz_t,t,\hdrift,c),
  \label{eq:baseline}
\end{equation}
and combine the low-frequency part of $\vT$ with the high-frequency part of $\vB$ as the projected target,
\begin{equation}
  \bv^{\star}=\LP(\vT)+\big(\vB-\LP(\vB)\big)=\vB+\LP\big(\vT-\vB\big),
  \label{eq:projection}
\end{equation}
where $\LP$ is a $k\times k$ box low-pass filter applied to each latent frame and channel.
And the student is trained with the loss: 
\begin{equation}
  \Loss_{\mathrm{P}}=\big\|\vS-\mathrm{sg}(\bv^{\star})\big\|_2^2.
  \label{eq:loss_p}
\end{equation}
Note that we obtain $\vB$ from the EMA teacher instead of the student, since a target whose high-frequency part is copied from $\vS$ leaves the high-frequency details unconstrained and leads to unstable training.
Besides, following SVI~\cite{li2025svi}, we feed the same clean history to the student and teacher with probability $p_{\mathrm{clean}}$ to discourage corrections when no drift is present.
In this case, $\hdrift=\hclean$ implies $\vT=\vB$, so the supervision leaves the teacher's prediction unchanged: $\bv^{\star}=\vT$.

\begin{table*}[!ht]
  \centering
  \footnotesize
  \setlength{\tabcolsep}{4.5pt}
  \caption{\textbf{Results in the 240\,s setting.} The best results are in \textbf{bold} and the second best are \underline{underlined}. Clean Forcing$^{*}$ is for reference only, as it uses a different number of sampling steps. \methodnew achieves almost all the best results.}
  \label{tab:main}
  \begin{tabular*}{\linewidth}{@{\extracolsep{\fill}}l cccccc ccc@{}}
    \toprule
     & \multicolumn{6}{c}{VBench-Long \up} & \multicolumn{3}{c}{Drift metrics} \\
    \cmidrule(lr){2-7}\cmidrule(l){8-10}
    Method & Total & Subj. & Bkg. & Motion & Aes. & Img. & \makecell{Img.\\drift \down} & $\Delta E$ \down & \makecell{Sharp.\\4th min \up} \\
    \midrule
    Clean Forcing$^{*}$~\cite{wang2026cleanforcing} & 79.17 & 92.47 & 94.16 & 96.83 & 59.00 & 63.61 & 0.03 & 3.93 & 0.43 \\
    \midrule
    Self Forcing~\cite{huang2025selfforcing} & 82.16 & \second{96.70} & 96.11 & 97.70 & 58.01 & 68.98 & 1.44 & 9.43 & \best{0.96} \\
    \quad + Clean Forcing$^{\dagger}$~\cite{wang2026cleanforcing} & 73.30 & 94.63 & 95.77 & \second{98.37} & 42.37 & 40.87 & 2.60 & 41.08 & 0.24 \\
    \quad + OPSD-V~\cite{liu2026opsdv} & \second{82.62} & \second{96.70} & \second{96.13} & 97.59 & \best{60.01} & \second{69.58} & \second{0.77} & \second{8.96} & 0.75 \\
    \quad + \methodnew (ours) & \best{83.68} & \best{97.56} & \best{96.74} & \best{98.68} & \second{59.27} & \best{70.08} & \best{0.58} & \best{4.96} & \second{0.89} \\
    \midrule
    LongLive~\cite{yang2025longlive} & \second{83.79} & \second{97.48} & \second{96.67} & \second{98.48} & \best{61.88} & \second{68.89} & 0.76 & 7.29 & \second{0.70} \\
    \quad + Clean Forcing$^{\dagger}$~\cite{wang2026cleanforcing} & 80.73 & 96.43 & 96.02 & 97.70 & 59.81 & 60.41 & \best{0.16} & \best{1.64} & 0.23 \\
    \quad + OPSD-V~\cite{liu2026opsdv} & 83.54 & 97.36 & 96.58 & 98.41 & \second{61.34} & 68.70 & 0.99 & 6.95 & 0.67 \\
    \quad + \methodnew (ours) & \best{84.07} & \best{97.71} & \best{96.81} & \best{98.63} & 60.77 & \best{70.40} & \second{0.38} & \second{5.35} & \best{0.76} \\
    \bottomrule
  \end{tabular*}
\end{table*}

\subsection{\Anchorname}
\label{sec:anchor}

As shown in \cref{sec:probe}, the most recent history strongly influences the generation of the next chunk, which means that once the opening chunks degrade, this degradation propagates to all subsequent chunks.
Hence, to preserve the opening quality during training, we supervise the first $K_{\mathrm{a}}$ chunks of each training example at all four sampler noise levels and regularize the student's predictions toward those of the frozen base model,
\begin{equation}
  \Loss_{\mathrm{A}}=\big\|\vS-\mathrm{sg}(\bv^{\mathrm{F}})\big\|_2^2,
  \label{eq:loss_a}
\end{equation}
where $\bv^{\mathrm{F}}$ denotes the frozen base model's prediction on the same noisy chunk and history as the student.

To make full use of the denser supervision brought by the longer supervision window of OPSD, we follow OPSD-V~\cite{liu2026opsdv} and supervise all sampler noise levels.
Specifically, at all four noise levels, we apply \cref{eq:loss_p} to each of the last $L_{\mathrm{d}}$ chunks and \cref{eq:loss_a} to each of the first $K_{\mathrm{a}}$ chunks, yielding $n_{\mathrm{d}}=4L_{\mathrm{d}}$ projection queries and $n_{\mathrm{a}}=4K_{\mathrm{a}}$ anchor queries.
The final objective averages over all queries,
\begin{equation}
  \Loss=\frac{1}{n_{\mathrm{d}}+n_{\mathrm{a}}}\Big(
    \sum_{q=1}^{n_{\mathrm{d}}}\Loss_{\mathrm{P}}^{(q)}
    +\sum_{q=1}^{n_{\mathrm{a}}}\Loss_{\mathrm{A}}^{(q)}\Big),
  \label{eq:total}
\end{equation}
where $q$ indexes the queries, and a query is the student's prediction of one chunk at one noise level.

\section{Experiments}
\label{sec:experiments}
\subsection{Experimental Settings}
\label{sec:exp_setup}

\paragraph{Dataset and pre-processing.}
Following~\cite{po2025bagger}, we collect real videos from Pexels~\cite{pexels} and filter them to clips of at least 480p and 56\,s.
We then remove clips with shot cuts detected with TransNetV2~\cite{soucek2024transnetv2}, keep those with reasonable motion according to optical flow~\cite{kroeger2016dis}, and filter out clips of low image quality measured by MUSIQ~\cite{ke2021musiq} and near-duplicates measured by perceptual hashing.
The videos cover people, nature, animals, objects, cities, and vehicles.
Each video is processed at $832\times480$ and encoded into latent chunks with the Wan2.1 VAE~\cite{wan2025}, with a caption of the whole video written by Qwen3-VL-8B~\cite{bai2025qwen3vl}.
In total, about 350 videos are used for training.

\paragraph{Base model and baselines.}
We apply \methodnew to two few-step AR video generators built on Wan2.1-T2V-1.3B~\cite{wan2025}, Self Forcing~\cite{huang2025selfforcing} and LongLive~\cite{yang2025longlive}, following OPSD-V~\cite{liu2026opsdv}, to show that it brings complementary gains on top of different generators.
We compare with two recent methods that post-train AR video generators against drift, OPSD-V~\cite{liu2026opsdv} and Clean Forcing~\cite{wang2026cleanforcing}.
For OPSD-V, we use its released weights for both base models.
For Clean Forcing, we use its released correctors for its 20-step causally adapted base, denoted by Clean Forcing$^{*}$, and for the 4-step Self Forcing, and re-train it on LongLive following its paper, denoting both 4-step versions by Clean Forcing$^{\dagger}$.

\paragraph{Implementation details.}
We train a LoRA adapter~\cite{hu2022lora} of rank 256 on the Self Forcing and LongLive backbones, as in OPSD-V~\cite{liu2026opsdv}.
The histories contain $L=33$ chunks, about 25\,s, after the shared prefix, and the offset $T$ takes $\{40,80,120,160\}$ chunks, which correspond to 30, 60, 90, and 120\,s.
We set the grafting strength $\lambda=0.5$, the kernel size of the low-pass filter $k=5$ ($40\times40$-pixels), and the clean-history probability $p_{\mathrm{clean}}=1/3$.
As in OPSD-V, the first six history chunks serve as a warm-up, and the remaining $L_{\mathrm{d}}=27$ chunks are supervised at all four noise levels, which gives $n_{\mathrm{d}}=108$ projection queries per sample, and the first $K_{\mathrm{a}}=2$ chunks give $n_{\mathrm{a}}=4K_{\mathrm{a}}=8$ anchor queries.
We train the adapter with AdamW at a learning rate of $10^{-5}$ for 300 steps on two H100 GPUs with a per-GPU batch size of 1.

\begin{decodefigure}{\textwidth}
  \centering
  \input{img/fig_qual}
  \caption{\textbf{Qualitative comparison.}
  Top: Self Forcing and its post-trained correctors; bottom: LongLive and its post-trained correctors.
  \methodnew achieves the best quality over long rollouts on different backbones.}
  \label{fig:qual}
\end{decodefigure}

\subsection{Evaluation Results}
\label{sec:main_results}

\paragraph{Benchmark and metrics.}
We evaluate our method on VBench-Long~\cite{huang2024vbenchpp}, a benchmark that extends VBench~\cite{huang2024vbench} to long videos and is adopted by most recent methods against drift~\cite{yang2025longlive,liu2026opsdv,cao2026recencyforcing,su2026sgfplus,xia2026agf,kuang2026historyforcing}.
Specifically, we adopt five of its dimensions, where \emph{subject consistency} and \emph{background consistency} measure the temporal consistency of the subject and of the background, both within each clip and across clips, \emph{motion smoothness} measures whether the motion is smooth across frames, \emph{aesthetic quality} measures the artistic value of each frame, and \emph{imaging quality} measures distortions.
The \emph{total score} averages the five dimensions following~\cite{yang2025longlive,xia2026agf}.
Besides, we introduce three additional metrics, \emph{imaging-quality drift}~\cite{zhang2025framepack,po2025bagger} as defined in Clean Forcing~\cite{wang2026cleanforcing}, \emph{color drift}, and \emph{sharpness}, to which the dimensions of VBench-Long are insensitive.
Intuitively, they measure how much the imaging quality falls from the first $20\%$ of a video to the whole video, how far the mean color of the last 30\,s moves from that of the opening seconds, and how much fine texture a video keeps relative to Self Forcing in its first undrifted 10\,s.
See the supplementary material for more details of these metrics.

\paragraph{Quantitative results.}
We use the first 120 prompts of MovieGen~\cite{polyak2024moviegen} as in OPSD-V~\cite{liu2026opsdv}, and evaluate videos with durations of 60\,s and 240\,s following ~\cite{su2026sgfplus,xia2026agf}.
We report the results of the two settings in \cref{tab:main} and \cref{tab:main60}.
Specifically, Clean Forcing overlooks that the drifted and real histories also differ in unpredictable content, which leads to a sharp drop in the two image-quality dimensions, aesthetic and imaging quality.
OPSD-V shows the same trend as \methodnew, but does not fully release the potential of OPSD, as it replaces the most recent history of the teacher.
Notably, Clean Forcing$^{\dagger}$ obtains the best imaging-quality drift and color drift on LongLive.
We attribute this to the more stable long-range generation of LongLive, under which the difference between the two histories comes mostly from content changes caused by plausible but different motions rather than from drift.
Clean Forcing therefore learns to blur the frames from the start.
This leaves little imaging quality to lose, while its plain regression pulls the colors back toward the opening.
This conclusion is cross-validated by the qualitative analysis and the ablation study.
In contrast, \methodnew achieves almost all the best scores on both base models and in both settings.

\begin{table}[!ht]
  \centering
  \small
  \setlength{\tabcolsep}{6pt}
  \caption{\textbf{Results in the 60\,s setting.} The best results are in \textbf{bold} and the second best are \underline{underlined}. Only the total score of VBench-Long is kept to save space.}
  \label{tab:main60}
  \begin{tabular*}{\linewidth}{@{\extracolsep{\fill}}l cccc@{}}
    \toprule
    Method & Total \up & \makecell{Img.\\drift \down} & $\Delta E$ \down & \makecell{Sharp.\\1st min \up} \\
    \midrule
    Clean Forcing$^{*}$~\cite{wang2026cleanforcing} & 79.18 & 0.58 & 3.68 & 0.45 \\
    \midrule
    Self Forcing~\cite{huang2025selfforcing} & \second{83.48} & \best{0.43} & \second{7.91} & \best{0.90} \\
    \quad + Clean Forcing$^{\dagger}$~\cite{wang2026cleanforcing} & 74.44 & 9.24 & 36.75 & 0.14 \\
    \quad + OPSD-V~\cite{liu2026opsdv} & 83.38 & \second{0.57} & 8.00 & 0.75 \\
    \quad + \methodnew (ours) & \best{84.38} & \second{0.57} & \best{4.37} & \second{0.86} \\
    \midrule
    LongLive~\cite{yang2025longlive} & \second{84.46} & 0.50 & 6.17 & \second{0.74} \\
    \quad + Clean Forcing$^{\dagger}$~\cite{wang2026cleanforcing} & 80.79 & \second{0.44} & \best{1.50} & 0.24 \\
    \quad + OPSD-V~\cite{liu2026opsdv} & 84.16 & 0.64 & 6.33 & 0.68 \\
    \quad + \methodnew (ours) & \best{84.68} & \best{0.31} & \second{4.49} & \best{0.79} \\
    \bottomrule
  \end{tabular*}
\end{table}

\begin{decodefigure}[!b]{0.90\textwidth}
  \centering
  \definecolor{cmselfroll}{HTML}{EB6834}
\definecolor{cmrealT}{HTML}{009E73}
\definecolor{cmgausseq}{HTML}{EDA100}
\definecolor{cmsvieq}{HTML}{E87BA4}
\definecolor{cmresampleeq}{HTML}{8064A2}
\definecolor{cmours}{HTML}{2A78D6}
\definecolor{tkgrid}{HTML}{E4E3DF}
\resizebox{0.76\linewidth}{!}{%
\begin{tikzpicture}
  \begin{axis}[
      scale only axis, width=280pt, height=145pt, font=\small,
      xmin=0.3242, xmax=0.8593, ymin=-0.4233, ymax=0.6686,
      xtick={0.4,0.5,0.6,0.7,0.8}, ytick={-0.4,-0.2,0,0.2,0.4,0.6},
      xlabel={Content similarity $\rightarrow$}, ylabel={Inherent drift similarity $\rightarrow$},
      axis lines=left, axis line style={draw=black!35, line width=0.4pt, -}, tick style={draw=black!35, line width=0.4pt},
      tick align=outside, tick pos=left, clip=false, xmajorgrids, ymajorgrids, grid style={draw=tkgrid, line width=0.4pt},
      scaled ticks=false, tick label style={/pgf/number format/fixed}, ylabel style={yshift=-2pt}, xlabel style={inner xsep=0pt, inner ysep=0.8pt, outer sep=0pt},
    ]
    \draw[draw=cmselfroll!25!white, line width=0.65pt, dash pattern=on 3pt off 2.5pt]
      (axis cs:0.3242,0.5776) -- (axis cs:0.8593,0.5776);
    \draw[draw=cmrealT!25!white, line width=0.65pt, dash pattern=on 3pt off 2.5pt]
      (axis cs:0.7729,-0.4233) -- (axis cs:0.7729,0.6686);
    \draw[->, >=stealth, draw=black!32, line width=0.65pt,
          dash pattern=on 2pt off 1.8pt, shorten <=5.2pt]
      (axis cs:0.7185,0.4345) -- (axis cs:0.7729,0.5776);
    \addplot[only marks, mark=*, mark size=4pt, mark options={draw=black, line width=1.1pt, fill=cmselfroll}, error bars/.cd, y dir=both, y explicit, error bar style={draw=cmselfroll, line width=0.7pt}] coordinates {(0.4475,0.5776) +- (0,0.0179)};
    \addplot[only marks, mark=*, mark size=4pt, mark options={draw=black, line width=1.1pt, fill=cmrealT}, error bars/.cd, y dir=both, y explicit, error bar style={draw=cmrealT, line width=0.7pt}] coordinates {(0.7729,-0.3323) +- (0,0.0089)};
    \addplot[only marks, mark=*, mark size=4pt, mark options={draw=white, line width=0.6pt, fill=cmgausseq}, error bars/.cd, y dir=both, y explicit, error bar style={draw=cmgausseq, line width=0.7pt}] coordinates {(0.3570,0.0388) +- (0,0.0063)};
    \addplot[only marks, mark=*, mark size=4pt, mark options={draw=white, line width=0.6pt, fill=cmsvieq}, error bars/.cd, y dir=both, y explicit, error bar style={draw=cmsvieq, line width=0.7pt}] coordinates {(0.7521,0.0468) +- (0,0.0068)};
    \addplot[only marks, mark=*, mark size=4pt, mark options={draw=white, line width=0.6pt, fill=cmresampleeq}, error bars/.cd, y dir=both, y explicit, error bar style={draw=cmresampleeq, line width=0.7pt}] coordinates {(0.8265,0.0386) +- (0,0.0064)};
    \addplot[only marks, mark=*, mark size=4pt, mark options={draw=white, line width=0.6pt, fill=cmours}, error bars/.cd, y dir=both, y explicit, error bar style={draw=cmours, line width=0.7pt}] coordinates {(0.7185,0.4345) +- (0,0.0153)};
    \node[font={\fontsize{9}{10.5}\selectfont}, text=cmselfroll, fill=white, inner sep=0.7pt, anchor=west, xshift=7pt] at (axis cs:0.4475,0.5776) {Own rollout};
    \node[font={\fontsize{9}{10.5}\selectfont}, text=cmrealT, inner sep=0pt, anchor=east, xshift=-7pt] at (axis cs:0.7729,-0.3323) {Real video};
    \node[font={\fontsize{9}{10.5}\selectfont}, text=cmgausseq, inner sep=0pt, anchor=west, xshift=7pt] at (axis cs:0.3570,0.0388) {Gaussian noise};
    \node[font={\fontsize{9}{10.5}\selectfont}, text=cmsvieq, inner sep=0pt, anchor=south, yshift=7pt] at (axis cs:0.7521,0.0468) {SVI};
    \node[font={\fontsize{9}{10.5}\selectfont}, text=cmresampleeq, fill=white, inner sep=0.7pt, inner xsep=0pt, outer xsep=0pt, anchor=north east, yshift=-7pt] at (axis cs:0.8593,0.0386) {Self-resampling};
    \node[font={\fontsize{9}{10.5}\selectfont\bfseries}, text=cmours, inner sep=0pt, anchor=east, xshift=-7pt] at (axis cs:0.7185,0.4345) {Drift Grafting (ours)};
    \node[font={\fontsize{9}{10.5}\selectfont}, text=black, fill=white, inner sep=0.4pt, anchor=south, yshift=4.5pt] at (axis cs:0.7729,0.5776) {the expected best};
  \end{axis}
\end{tikzpicture}%
}
  \caption{\textbf{Comparison with other methods of corrupting the history.}
  SVI~\cite{li2025svi} and Self-resampling~\cite{guo2025resampling} achieve a higher content similarity, as they lightly re-denoise the same content, but do not reflect the drift tendency of the model. Only \emph{Drift Grafting} preserves both the content and the inherent drift.}
  \label{fig:construction_map}
\end{decodefigure}

\paragraph{Qualitative analysis.}
\label{sec:qual}
We first present key frames of the generated videos on different backbones in \cref{fig:qual}.
Specifically, Clean Forcing$^{\dagger}$ shows severe degradation on Self Forcing and heavier blur on LongLive, which is consistent with the trend in the quantitative analysis.
OPSD-V corrects the drift well compared with the base model, but still shows visible drift as the rollout grows longer.
In contrast, \methodnew performs best in several aspects, including the subject, the background, the image quality, the color, and the sharpness.
See the supplementary material for the videos, which show the results more intuitively.

\subsection{Analysis}
\label{sec:exp_analysis}

\paragraph{Properties of grafted histories.}
Constructing corrupted histories is a common practice in forcing-based training methods against drift~\cite{chen2024diffusionforcing,valevski2024gamengen,li2025svi,guo2025resampling}.
As analyzed in \cref{sec:explore}, the ideal histories in an OPSD-style setting retain the inherent drift of the model, while sharing as much content as possible with the clean history.
We therefore compare our \emph{Drift Grafting} with other corruptions in terms of content similarity and inherent drift similarity, following~\cite{wang2026cleanforcing}.
As shown in \cref{fig:construction_map}, \emph{Drift Grafting} is the closest to the own rollout in inherent drift similarity, while staying close to the real video in content similarity.

\paragraph{High-frequency content analysis of grafted histories.}
We analyze 1,000 training histories built from our Pexels videos. For each latent frame, we take the residual of the $5\times5$ box low-pass $\LP$ used in the target projection as its high-frequency band, and measure the energy of a band as the sum of its squared values.
As shown in \cref{tab:bands}, the high-frequency bands of $\hist^{\mathrm{S}}(T)$ and $\hist^{\mathrm{R}}(T)$ are uncorrelated, and the overlaid details are mostly unrelated textures caused by their different contents rather than the drift, which cannot be predicted from the grafted history.
Therefore, applying the \emph{Target Projection Supervision} to the grafted histories is nearly lossless.
More details are provided in the supplementary material.

\begin{decodetable}[!ht]{0.80\textwidth}
  \centering
  \small
  \setlength{\tabcolsep}{4pt}
  \caption{\textbf{High-frequency analysis of ($\hist^{\mathrm{S}}$, $\hist^{\mathrm{R}}$) and $\hist^{\mathrm{S}}-\hist^{\mathrm{R}}$.} The results show that unrelated textures dominate the high-frequency energy of the deviation, while the drift accounts for a small part.}
  \label{tab:bands}
  \begin{tabular}{@{}>{\centering\arraybackslash}p{\dimexpr(\linewidth-4\tabcolsep)/3+8pt\relax}
    *{2}{>{\centering\arraybackslash}p{\dimexpr(\linewidth-4\tabcolsep)/3-4pt\relax}}@{}}
    \toprule
    \multirow{2}{*}{\makecell{High-frequency correlation\\$(\hist^{\mathrm{S}}, \hist^{\mathrm{R}})$}}
      & \multicolumn{2}{c@{}}{High-frequency energy share in $\hist^{\mathrm{S}}-\hist^{\mathrm{R}}$} \\
    \cmidrule(lr){2-3}
      & Unrelated textures & Drift \\
    \midrule
    0.006 & 84\% & 16\% \\
    \bottomrule
  \end{tabular}
\end{decodetable}

\paragraph{Visualization of Drift Grafting and \Anchorname.}
\cref{fig:graft_anchor}(a) visualizes the construction of the grafted history.
We can see that the content and the drift change at the same time from $\hist^{\mathrm{R}}(T)$ to $\hist^{\mathrm{S}}(T)$, and the grafted history $\hdrift$ in the bottom-right shows the drift from $\hist^{\mathrm{S}}(T)$ on the content base of $\hclean$.
\cref{fig:graft_anchor}(b) shows the difference between the first frames without and with the \anchorname, and the version with the \anchorname has better details and sharpness.

\begin{decodefigure}[!b]{0.90\textwidth}
  \centering
  \input{img/fig_graft_anchor}
  \caption{\textbf{(a)} $\hdrift$ contains both the content base and the drift.
  \textbf{(b)} The first frame with the \anchorname shows better sharpness and details.}
  \label{fig:graft_anchor}
\end{decodefigure}

\subsection{Ablation Study}
\label{sec:ablation}

\begin{table}[!ht]
  \centering
  \small
  \setlength{\tabcolsep}{5pt}
  \caption{\textbf{Ablation study of each component in the 240\,s setting}. Base means our dense online training setting without all components, and SF is Self Forcing~\cite{huang2025selfforcing}. Base and SF (gray) are for reference and are not ranked. The results show the effectiveness of each design, and combining them gives the best results.}
  \label{tab:ablation}
  \begin{tabular*}{\linewidth}{@{\extracolsep{\fill}}l ccc cccc@{}}
    \toprule
     & Graft. & Proj. & Anchor & Total \up & \makecell{Img.\\drift \down} & $\Delta E$ \down & \makecell{Sharp.\\4th min \up} \\
    \midrule
    \textcolor{black!55}{Base} &  &  &  & \textcolor{black!55}{80.67} & \textcolor{black!55}{1.33} & \textcolor{black!55}{3.55} & \textcolor{black!55}{0.26} \\
    \textcolor{black!55}{SF} &  &  &  & \textcolor{black!55}{82.16} & \textcolor{black!55}{1.44} & \textcolor{black!55}{9.43} & \textcolor{black!55}{0.96} \\
    \midrule
    (A) & \cmark &  &  & 82.08 & \second{0.63} & 7.37 & 0.45 \\
    (B) &  & \cmark &  & 81.97 & 1.04 & 8.80 & 0.59 \\
    (C) &  &  & \cmark & 80.69 & 1.28 & \best{3.56} & 0.28 \\
    (D) & \cmark & \cmark &  & \second{83.63} & 0.77 & 5.46 & \second{0.79} \\
    (E) & \cmark & \cmark & \cmark & \best{83.68} & \best{0.58} & \second{4.96} & \best{0.89} \\
    \bottomrule
  \end{tabular*}
\end{table}

To further verify the effect of each proposed component, we conduct ablation experiments in \cref{tab:ablation}.
Specifically, Base regresses the student onto the teacher without all the designs. Its low color drift verifies that the regression pulls the colors back to those of the real video, while it is the blurriest variant and even scores below SF, confirming that regressing onto unpredictable content averages out the details.
(A) Compared with Base, \emph{Drift Grafting} alone clearly improves the sharpness, the imaging-quality and the total VBench-Long score, as the grafted history keeps the content of the clean history. Compared with SF, it reduces both drifts but is still blurry, since the high-frequency content of the grafted history cannot be predicted and is averaged by the regression.
(B) Applying \emph{Target Projection Supervision} alone also makes the outputs sharper than Base, as it removes the unpredictable high-frequency content from the supervision, but it stays blurrier than (D) and only slightly reduces the drift of SF, as the low-frequency band of a raw rollout still carries unpredictable content changes besides the drift.
(D) Combining \emph{Drift Grafting} and \emph{Target Projection Supervision} largely restores the sharpness and clearly raises the total VBench-Long score above both Base and SF, which shows that the two components are complementary.
(C) and (E) show the improvement of \anchorname whether it is added to Base or to (D), which shows the importance of a good opening.

\section{Conclusion}
\label{sec:conclusion}

In this paper, we revisit on-policy self-distillation (OPSD) for long autoregressive video generation and find that the drift co-occurs with natural motion, whose unpredictable content degrades the output under the regression loss of OPSD.
Based on this finding, we propose \methodnew, a novel self-distillation framework, which decouples the unpredictable content from the drift on both the data and the training sides.
On the data side, we introduce \emph{Drift Grafting} to reconstruct student histories that keep the real content while carrying the student's own online drift. On the training side, we propose \emph{Target Projection Supervision} to let the teacher supervise only the low-frequency band, and a \anchorname to keep the opening from degrading.
Extensive analyses and experiments on two backbones not only show that \methodnew surpasses state-of-the-art self-distillation methods on VBench-Long and on additional drift-sensitive metrics, but also demonstrate the effectiveness of each component.

{
  \small
  \setlength{\bibsep}{5pt plus 1pt minus 0.5pt}
  \bibliographystyle{ieeenat_fullname}
  \bibliography{ref/references}
}

\clearpage
\let\floatpagefraction\DecodeDefaultFloatPageFraction
\appendix
\renewcommand{\topfraction}{0.8}
\setlength{\parskip}{3pt plus 0.5pt minus 0.5pt}
\setlength{\textfloatsep}{9pt plus 2pt minus 1pt}
\setlength{\intextsep}{9pt plus 2pt minus 1pt}
\setlength{\floatsep}{9pt plus 2pt minus 1pt}
\titlespacing*{\subsection}{0pt}{9pt plus 2pt minus 1pt}{4pt plus 1pt minus 1pt}
\suppressfloats[t]
\section*{Appendix}
\phantomsection
\addcontentsline{toc}{section}{Appendix}
\setcounter{figure}{0}\renewcommand{\thefigure}{S\arabic{figure}}
\setcounter{table}{0}\renewcommand{\thetable}{S\arabic{table}}
\setcounter{equation}{0}\renewcommand{\theequation}{S\arabic{equation}}
\setcounter{algorithm}{0}\renewcommand{\thealgorithm}{S\arabic{algorithm}}
\makeatletter
\def\theHsection{supp.\Alph{section}}
\def\theHfigure{supp.\arabic{figure}}
\def\theHtable{supp.\arabic{table}}
\def\theHequation{supp.\arabic{equation}}
\def\theHalgorithm{supp.\arabic{algorithm}}
\makeatother
In this supplementary material, we provide the implementation details (\cref{sec:supp_impl}), the details of the experiments (\cref{sec:supp_eval}), the details of the analysis (\cref{sec:supp_analysis}), additional experiments (\cref{sec:supp_addexp}), and additional ablation studies (\cref{sec:supp_strict}).

\section{Implementation Details}
\label{sec:supp_impl}

\subsection{Training Algorithm}
\label{sec:supp_alg}
\Cref{alg:supp_step} gives one training step of \methodnew, using the notation of the main paper.
The algorithm writes the histories $\hclean$ and $\hdrift$ as a whole, and we further specify how they are read in training and at inference.
During training, following OPSD-V~\cite{liu2026opsdv}, the teacher and the student share the first real chunk $\bar{\bx}^{0}$ as a persistent attention sink.
To predict chunk $i$, the teacher attends to the sink and the two most recent real chunks $\bar{\bx}^{i-2:i-1}$, and the student to the sink and the two most recent grafted chunks $\bx^{i-2:i-1}$.
Each network attends to these chunks through key-value entries that it computes itself from the clean chunk ($t=0$), and the main paper omits this step for brevity.
The first $L-L_{\mathrm{d}}=6$ history chunks serve as a warm-up without supervision.
At inference, the student follows the same key-value cache policy, with its first generated chunk as the sink and its two most recent generated chunks.

\begin{decodealgorithm}[htbp]{0.90\textwidth}
  \caption{One training step of \methodnew.}
  \label{alg:supp_step}
  \footnotesize
  \algrenewcommand\algorithmicindent{1.1em}
  \begin{algorithmic}[1]
    \Require Student $\vS$, EMA teacher $\vbase$, frozen base model $\bv^{\mathrm{F}}$; history length $L$, grafting strength $\lambda$, low-pass filter $\LP$, probability of a clean sample $p_{\mathrm{clean}}$, projection chunks $L_{\mathrm{d}}$, anchor chunks $K_{\mathrm{a}}$.
    \State Sample a real video $\bar{\bx}^{0:N}$ with caption $c$ and offset $T$.
    \State $\hclean\gets\bar{\bx}^{1:L}$
    \If{with probability $p_{\mathrm{clean}}$}
      \State $\hdrift\gets\hclean$
    \Else
      \State roll out the online student from $\bar{\bx}^{0}$ to obtain $\tilde{\bx}^{1:T+L}$
      \State $\hist^{\mathrm{S}}(T)\gets\tilde{\bx}^{T+1:T+L}$,\; $\hist^{\mathrm{R}}(T)\gets\bar{\bx}^{T+1:T+L}$
      \State $\hdrift\gets\hclean+\lambda\big(\hist^{\mathrm{S}}(T)-\hist^{\mathrm{R}}(T)\big)$
    \EndIf
    \State $\bx^{0}\gets\bar{\bx}^{0}$,\; $\bx^{1:L}\gets\hdrift$
    \For{$i=0,\dots,L$}
      \For{$t\in$ four noise levels $\{t_1,t_2,t_3,t_4\}$}
        \If{$i>L-L_{\mathrm{d}}$ \textbf{or} $i<K_{\mathrm{a}}$}
          \State $\bz^{i}_{t}\gets(1-t)\,\bx^{i}+t\beps$,\; $\beps\sim\mathcal{N}(0,I)$
          \State $\vS\gets\vS(\bz^{i}_{t},t,\hdrift,c)$
          \If{$i>L-L_{\mathrm{d}}$} \Comment{projection query}
            \State $\vT\gets\vbase(\bz^{i}_{t},t,\hclean,c)$
            \State $\vB\gets\vbase(\bz^{i}_{t},t,\hdrift,c)$
            \State $\bv^{\star}\gets\vB+\LP\big(\vT-\vB\big)$
            \State $\ell\gets\big\|\vS-\mathrm{sg}(\bv^{\star})\big\|_2^2$
          \Else \Comment{anchor query}
            \State $\bv^{\mathrm{F}}\gets\bv^{\mathrm{F}}(\bz^{i}_{t},t,\hdrift,c)$
            \State $\ell\gets\big\|\vS-\mathrm{sg}(\bv^{\mathrm{F}})\big\|_2^2$
          \EndIf
        \EndIf
      \EndFor
      \State write $\bar{\bx}^{i}$ into the history on $\hclean$ and $\bx^{i}$ into those on $\hdrift$
    \EndFor
    \State update $\theta$ with the mean of $\ell$
  \end{algorithmic}
\end{decodealgorithm}

\subsection{Training Configuration}
\label{sec:supp_config}
\Cref{tab:supp_hparams} summarizes the complete hyperparameters.
We insert LoRA adapters into all linear layers of the 30 transformer blocks, covering self-attention, cross-attention and feed-forward layers.
For Self Forcing~\cite{huang2025selfforcing}, we train a freshly initialized adapter on top of the released model, while for LongLive~\cite{yang2025longlive}, we continue training from its released LoRA weights, as in OPSD-V~\cite{liu2026opsdv}.
In summary, \methodnew is aligned with OPSD-V in the key-value cache management of both training and inference and in the training configuration, to fairly demonstrate its effectiveness.

\begin{table}[!ht]
  \caption{\textbf{Training configuration} of \methodnew on both backbones.}
  \label{tab:supp_hparams}
  \centering
  \footnotesize
  \setlength{\tabcolsep}{3pt}
  \begin{tabular}{@{}>{\raggedright\arraybackslash}p{0.5\linewidth}>{\raggedright\arraybackslash}p{\dimexpr0.5\linewidth-2\tabcolsep\relax}@{}}
    \toprule
    Setting & Value \\
    \midrule
    LoRA rank / scaling / dropout & 256 / 256 / 0 \\
    Optimizer / learning rate & AdamW / $10^{-5}$ \\
    Warm-up & 10 steps \\
    Adam coefficients / weight decay & $(0, 0.999)$ / 0 \\
    Denoising timesteps / timestep shift & $[1000, 750, 500, 250]$ / 5 \\
    History length $L$ / chunk size & 33 chunks / 3 latent frames \\
    Offset $T$ & $\{40, 80, 120, 160\}$ chunks \\
    Attention window / persistent sink & 4 / 1 chunks \\
    Projection queries & chunks 7--33 ($L_{\mathrm{d}}=27$) \\
    Anchor queries & chunks 0--1 ($K_{\mathrm{a}}=2$) \\
    Grafting strength $\lambda$ & 0.5 \\
    Probability of a clean sample $p_{\mathrm{clean}}$ & $1/3$ \\
    Low-pass filter $\LP$ & $5{\times}5$ box filter ($k=5$) \\
    Updates / per-GPU batch size & 300 / 1 \\
    Hardware & 2 H100 GPUs \\
    \bottomrule
  \end{tabular}
\end{table}

\section{Experiments Details}
\label{sec:supp_eval}

\subsection{Metrics}
\label{sec:supp_metrics}
Following~\cite{yang2025longlive,xia2026agf}, we report five main dimensions of VBench-Long~\cite{huang2024vbenchpp}, which are subject consistency, background consistency, motion smoothness, aesthetic quality, and imaging quality, together with their averaged total score, which is their mean after the official normalization of VBench, same as LongLive~\cite{yang2025longlive}.
In addition, we adopt three drift metrics, which are imaging-quality drift, color drift, and sharpness.
These metrics are detailed below.

\paragraph{Subject and background consistency.}
Both dimensions measure the temporal consistency of frame features, within each 2\,s clip and across clips.
Each score averages four terms with equal weights: within a clip, the cosine similarity of every frame to its preceding frame and to the first frame of the clip; across clips, the similarity of the first frame of every clip to that of the preceding clip and to that of the first clip.
The within-clip terms use DINO~\cite{caron2021dino}  features for the subject and CLIP~\cite{radford2021clip}  features for the background, and the cross-clip terms use DINOv2~\cite{oquab2024dinov2} and DreamSim~\cite{fu2023dreamsim} features, respectively.

\paragraph{Motion smoothness.}
Motion smoothness is evaluated with the AMT-S video interpolation model~\cite{li2023amt}: every other frame is dropped and reconstructed from its neighbors, and the score is the reconstruction accuracy.

\paragraph{Aesthetic and imaging quality.}
Aesthetic quality is predicted by the LAION aesthetic predictor built on CLIP features, and imaging quality by MUSIQ~\cite{ke2021musiq} trained on SPAQ~\cite{fang2020spaq}, with the longer side of each frame resized to at most 512 pixels.
Both scores are computed per frame, and averaged over the video.

\begin{decodefigure}[t]{0.90\textwidth}
  \centering
  \input{img/fig_supp_permin_sf}
  \caption{\textbf{Performance at different durations on Self Forcing.} Each metric is computed on the first 60, 120, 180 and 240\,s of the videos of \cref{tab:main} in the main paper, with sharpness taken on the last minute of each duration. A row that lies far outside the range of the others is not drawn, and its range over the four durations is given in the panel.}
  \label{fig:supp_permin_sf}
\end{decodefigure}
\begin{decodefigure}[t]{0.90\textwidth}
  \centering
  \input{img/fig_supp_permin_ll}
  \caption{\textbf{Performance at different durations on LongLive}, in the layout of \cref{fig:supp_permin_sf}. Notably, the imaging quality and sharpness of Clean Forcing$^{\dagger}$ are far below those of the other methods from the first minute on, which leaves little room for a further drop in imaging quality or a further shift in color, so the two metrics computed from the difference between the early and the late part of a video appear favorable.}
  \label{fig:supp_permin_ll}
\end{decodefigure}
\paragraph{Imaging-quality drift.}
FramePack~\cite{zhang2025framepack} first quantifies drift as the contrast of a quality metric between the start and the end of a video.
We adopt the form of BAgger~\cite{po2025bagger}, also used by Clean Forcing~\cite{wang2026cleanforcing}, which is the mean imaging quality of the first $20\%$ of a video minus that of the whole video.
A positive value indicates that the imaging quality degrades over time.

\paragraph{Color drift.}
Aesthetic and imaging quality score every frame on its own and never compare it with the opening of the video, so a frame whose colors have shifted, yet remain within a plausible range for a single image, still scores well.
Therefore, we introduce the color drift metric, which evaluates the low-frequency content of the frames.
Specifically, frames are sampled at 1\,fps and converted to CIELAB, and the color drift $\Delta E$ is the Euclidean distance between the mean color of the opening of a video (from 1\,s to 5\,s) and that of its last 30\,s.
A lower value indicates a more stable color.

\paragraph{Sharpness.}
Aesthetic and imaging quality also downsize the frame before scoring (to 224 pixels for the aesthetic predictor and to a longer side of 512 pixels for the imaging-quality predictor), so a frame that has lost its fine texture still scores well.
Therefore, we introduce the sharpness metric, which evaluates their high-frequency content.
Specifically, we subtract a strongly blurred copy of the grayscale frame from a slightly blurred one (Gaussian blurs of 3 and 1.2 pixels), which keeps only details a few pixels wide, such as hair, foliage and fabric, and take the mean square of the result as the texture energy.
Sharpness is this energy averaged over a window of the video at 1\,fps, divided by that of the first 10\,s of the Self Forcing video of the same prompt, which has not drifted yet.

\subsection{Performance at Different Durations}
\label{sec:supp_permin}
The results in \cref{tab:main,tab:main60} in the main paper are evaluated on the first 120 prompts of MovieGen~\cite{polyak2024moviegen}, as in OPSD-V~\cite{liu2026opsdv}, at durations of 240\,s and 60\,s.
However, the final scores alone do not show how drift develops over the course of a video. In particular, a low drift score can also come from a video that is already degraded at its start.
We therefore evaluate the eight metrics on the first 60, 120, 180 and 240\,s of the 240\,s videos in \cref{fig:supp_permin_sf,fig:supp_permin_ll}.
On both base models, \methodnew achieves the best subject consistency, background consistency, motion smoothness and imaging quality at every duration, together with the lowest color drift on Self Forcing and the highest sharpness on LongLive.
It also remains competitive with the best method in aesthetic quality.
On LongLive, Clean Forcing$^{\dagger}$~\cite{wang2026cleanforcing} obtains the lowest color drift and the lowest imaging-quality drift.
However, its imaging quality and sharpness are far below those of the other methods from the first minute on, which leaves little room for a further drop in imaging quality or a further shift in color, so the two metrics computed from the difference between the early and the late part of a video appear favorable.

\subsection{Dynamic Degree over Time}
\label{sec:supp_dynratio}
\begin{decodefigure}[t]{0.90\textwidth}
  \centering
  \definecolor{pmgrey}{HTML}{8A8A86}
\definecolor{pmorange}{HTML}{EB6834}
\definecolor{pmaqua}{HTML}{1BAF7A}
\definecolor{pmblue}{HTML}{2A78D6}
\definecolor{pmgrid}{HTML}{E4E3DF}
\begin{tikzpicture}
  \begin{axis}[name=p0, ylabel={Ratio to the first 10\,s}, ylabel style={font=\small, yshift=-3pt}, scale only axis, width=0.39\linewidth, height=2.8cm, font=\small,
      title={Self Forcing}, title style={font=\scriptsize, yshift=-5pt},
      xmin=42, xmax=306, xtick={60,120,180,240}, xlabel={duration (s)}, xlabel style={font=\scriptsize, yshift=3pt, xshift=-0.0336\columnwidth},
      ymin=0.8, ymax=1.6, ytick={0.8,1,1.2,1.4,1.6},
      yticklabel style={/pgf/number format/fixed, /pgf/number format/fixed zerofill, /pgf/number format/precision=1}, ticklabel style={font=\scriptsize},
      axis lines=left, axis line style={draw=black!35, line width=0.4pt, -}, tick style={draw=black!35, line width=0.4pt},
      tick align=outside, tick pos=left, ymajorgrids, grid style={draw=pmgrid, line width=0.4pt}, clip=false,
      legend to name=dynlegend, legend columns=4, legend style={draw=none, fill=none, font=\scriptsize, /tikz/every even column/.append style={column sep=8pt}}, legend cell align=left,
    ]
    \draw[black!55, line width=0.5pt, densely dashed] (axis cs:42,1) -- (axis cs:258,1);
    \addplot[color=pmgrey, line width=0.9pt, mark=*, mark size=1.5pt] coordinates {(60,1.0500) (120,1.0747) (180,1.0728) (240,1.0876)};
    \addlegendentry{Base model}
    \addplot[color=pmorange, line width=0.9pt, mark=square*, mark size=1.5pt] coordinates {(60,1.2269) (120,1.1915) (180,1.4005) (240,1.4279)};
    \addlegendentry{+ Clean Forcing$^{\dagger}$}
    \addplot[color=pmaqua, line width=0.9pt, mark=triangle*, mark size=1.5pt] coordinates {(60,1.0430) (120,1.0968) (180,1.0610) (240,1.1020)};
    \addlegendentry{+ OPSD-V}
    \addplot[color=pmblue, line width=0.9pt, mark=diamond*, mark size=1.5pt] coordinates {(60,0.9297) (120,1.0465) (180,1.0079) (240,1.0205)};
    \addlegendentry{+ \methodnew (ours)}
    \node[anchor=west, inner sep=0.6pt, fill=white, font=\scriptsize, text=pmgrey!80!black] at (axis cs:263.4,1.0700) {62.0};
    \node[anchor=west, inner sep=0.6pt, fill=white, font=\scriptsize, text=pmorange!80!black] at (axis cs:263.4,1.4279) {29.1};
    \draw[pmaqua, line width=0.3pt] (axis cs:247.8,1.1020) -- (axis cs:261.6,1.1600);
    \node[anchor=west, inner sep=0.6pt, fill=white, font=\scriptsize, text=pmaqua!80!black] at (axis cs:263.4,1.1600) {64.1};
    \draw[pmblue, line width=0.3pt] (axis cs:247.8,1.0205) -- (axis cs:261.6,0.9800);
    \node[anchor=west, inner sep=0.6pt, fill=white, font=\scriptsize, text=pmblue!80!black] at (axis cs:263.4,0.9800) {49.2};
  \end{axis}
  \begin{axis}[name=p1, at={($(p0.south east)+(0.9cm,0)$)}, anchor=south west, scale only axis, width=0.39\linewidth, height=2.8cm, font=\small,
      title={LongLive}, title style={font=\scriptsize, yshift=-5pt},
      xmin=42, xmax=306, xtick={60,120,180,240}, xlabel={duration (s)}, xlabel style={font=\scriptsize, yshift=3pt, xshift=-0.0336\columnwidth},
      ymin=0.8, ymax=1.6, ytick={0.8,1,1.2,1.4,1.6},
      yticklabel style={/pgf/number format/fixed, /pgf/number format/fixed zerofill, /pgf/number format/precision=1}, ticklabel style={font=\scriptsize},
      axis lines=left, axis line style={draw=black!35, line width=0.4pt, -}, tick style={draw=black!35, line width=0.4pt},
      tick align=outside, tick pos=left, ymajorgrids, grid style={draw=pmgrid, line width=0.4pt}, clip=false,
    ]
    \draw[black!55, line width=0.5pt, densely dashed] (axis cs:42,1) -- (axis cs:258,1);
    \addplot[color=pmgrey, line width=0.9pt, mark=*, mark size=1.5pt] coordinates {(60,1.2426) (120,1.3348) (180,1.3468) (240,1.4014)};
    \addplot[color=pmorange, line width=0.9pt, mark=square*, mark size=1.5pt] coordinates {(60,0.9461) (120,1.0069) (180,0.9988) (240,0.9938)};
    \addplot[color=pmaqua, line width=0.9pt, mark=triangle*, mark size=1.5pt] coordinates {(60,1.2342) (120,1.3352) (180,1.3346) (240,1.3216)};
    \addplot[color=pmblue, line width=0.9pt, mark=diamond*, mark size=1.5pt] coordinates {(60,1.1564) (120,1.2561) (180,1.2515) (240,1.3061)};
    \draw[pmgrey, line width=0.3pt] (axis cs:247.8,1.4014) -- (axis cs:261.6,1.4330);
    \node[anchor=west, inner sep=0.6pt, fill=white, font=\scriptsize, text=pmgrey!80!black] at (axis cs:263.4,1.4330) {51.8};
    \node[anchor=west, inner sep=0.6pt, fill=white, font=\scriptsize, text=pmorange!80!black] at (axis cs:263.4,0.9938) {44.0};
    \draw[pmaqua, line width=0.3pt] (axis cs:247.8,1.3216) -- (axis cs:261.6,1.3430);
    \node[anchor=west, inner sep=0.6pt, fill=white, font=\scriptsize, text=pmaqua!80!black] at (axis cs:263.4,1.3430) {58.1};
    \draw[pmblue, line width=0.3pt] (axis cs:247.8,1.3061) -- (axis cs:261.6,1.2530);
    \node[anchor=west, inner sep=0.6pt, fill=white, font=\scriptsize, text=pmblue!80!black] at (axis cs:263.4,1.2530) {48.3};
  \end{axis}
  \node[anchor=south] at ($(p0.outer north west)!0.5!(p1.outer north east)+(0,0.02cm)$) {\pgfplotslegendfromname{dynlegend}};
\end{tikzpicture}
  \caption{\textbf{Dynamic degree relative to the opening.} Ratio of the dynamic degree of each minute of the 240\,s videos of \cref{tab:main} in the main paper to that of their first 10\,s, on Self Forcing (left) and on LongLive (right). 
  The number beside each curve is the dynamic degree of the whole 240\,s videos.}
  \label{fig:supp_dynratio}
\end{decodefigure}
\begin{decodefigure}[!t]{\textwidth}
  \centering
  \input{img/fig_supp_dyncases}
  \caption{\textbf{Dynamic degree over time on two prompts.} Each example compares LongLive (top) and + \methodnew (bottom) at four times from left to right, with their dynamic degree below computed following the protocol of VBench. The dashed lines mark the times of the frames, which we sample at the smallest unit of the dynamic degree computation.}
  \label{fig:supp_dyncases}
\end{decodefigure}
Dynamic degree is also a common dimension of VBench~\cite{huang2024vbench}, which measures how much a video moves.
Specifically, RAFT~\cite{teed2020raft} estimates the optical flow between adjacent frames sampled at 8\,fps, and a 2\,s clip is counted as dynamic if its fastest-moving $5\%$ of pixels move by more than $11.25$ pixels on average in at least four frame pairs.
The score is the fraction of dynamic clips.
However, this metric is not suitable for long-horizon rollouts: a higher dynamic degree does not necessarily indicate better visual quality, as stronger motion can also come from camera drift or structural degradation.
This same finding is discussed in detail by the concurrent work against drift, AGF~\cite{xia2026agf}, in both its main paper and its appendix, and we show a similar analysis in \cref{fig:supp_dyncases}.
In the first prompt, the dynamic degree of LongLive rises only where its frames drift, which means that it comes from the drift.
In the second prompt, which asks for motion, \methodnew still maintains stable motion, which shows that the success of our method does not come from collapsing the video into static frames.

Meanwhile, we argue that, for long-horizon rollouts without prompt changes, the dynamic degree of each minute should stay close to that of the first 10\,s, which is regarded as not drifted yet: the closer their ratio is to one, the more consistent the long-horizon behavior.
Therefore, we report the ratio of the dynamic degree of each minute of the 240\,s videos to that of their first 10\,s, both averaged over the 120 prompts, in \cref{fig:supp_dynratio}, where the absolute dynamic degree is also reported for reference.
On Self Forcing, \methodnew performs the best, with a ratio that stays the closest to one from the second minute on, whereas that of Clean Forcing$^{\dagger}$ grows over time, which is consistent with the collapse of its frames.
On LongLive, the frames of Clean Forcing$^{\dagger}$ are degraded from the start, with very low imaging quality and sharpness, and change little afterwards, so its ratio near one only appears favorable.
Apart from it, \methodnew shows the smallest growth of the ratio in every minute, which indicates a more stable long-horizon behavior.
As for the absolute dynamic degree, that of \methodnew on both base models is comparable to that of LongLive, which is generally considered to drift less than Self Forcing.
This score, together with the supplementary videos, also shows that the gain of \methodnew does not come from collapsing the video into static frames.

\Needspace*{5\baselineskip}
\section{Analysis Details}
\label{sec:supp_analysis}

\subsection{Drift Similarity and Content Similarity}
\label{sec:supp_cmap}
We inherit the ideas of the DINO similarity in Clean Forcing~\cite{wang2026cleanforcing}, and further extend them into the definitions of content similarity and inherent drift similarity, which we use in \cref{fig:construction_map} of the main paper to show that our grafted histories preserve both the content and the inherent drift at the same time.
Specifically, the content similarity of a corrupted history $\hist$ is the frame-wise DINO similarity between $\hist$ and the clean history $\hclean$.
The inherent drift similarity compares how the histories change the prediction of the model.
We feed Self Forcing~\cite{huang2025selfforcing} the same noisy input at the same noise level under different histories, and denote its estimate of the next chunk under a history $\hist$ by $\hat{\bx}_0(\hist)$.
Here, $\hist$ is the history constructed by each method in \cref{fig:construction_map}, \eg the grafted history or the history corrupted by Gaussian noise.
The inherent drift similarity of $\hist$ is the cosine similarity between the effect of $\hist$ on the model, $\hat{\bx}_0(\hclean)-\hat{\bx}_0(\hist)$, and the effect of the real drift on the model, $\hat{\bx}_0(\hist^{\mathrm{R}}(T))-\hat{\bx}_0(\hist^{\mathrm{S}}(T))$, where $\hist^{\mathrm{S}}(T)$ is the model's own rollout and $\hist^{\mathrm{R}}(T)$ the real video at the same positions.
\Cref{fig:construction_map} of the main paper intuitively shows that the grafted history is the data that best meets our need for similar content and similar drift.
We further conduct comparison experiments to show the impact of the histories of different constructions on the final results in \cref{sec:supp_perturb}, which also demonstrate the effectiveness of our \emph{Drift Grafting}.

\begin{decodetable}[t]{0.70\textwidth}
  \centering
  \footnotesize
  \setlength{\tabcolsep}{3pt}
  \caption{\textbf{Content similarity across generation seeds.} Across seeds compares two rollouts under different seeds, and Seed vs.\ real compares a rollout with the real video at the same positions.}
  \label{tab:supp_seeds_simple}
  \begin{tabular*}{\linewidth}{@{\extracolsep{\fill}}l cc@{}}
    \toprule
     & Across seeds & Seed vs.\ real \\
    \midrule
    Content similarity & 0.72 & 0.60 \\
    \bottomrule
  \end{tabular*}
\end{decodetable}

\subsection{Drift and Content across Noise Seeds}
\label{sec:supp_cooccur}
As shown in the main paper, the drift co-occurs with natural content change. Here, we further provide the quantitative analysis.
Specifically, as described in the main paper, we roll out Self Forcing~\cite{huang2025selfforcing} from the first chunk of 100 real videos for 31.5\,s with four noise seeds each, and compare the window of 21--30\,s across the seeds and with the real video.
The content similarity is computed in the same way as in \cref{sec:supp_cmap}.
For the drift, we take the change that a history brings to the prediction of the model relative to the real video at the same positions as its drift direction, and report the cosine similarity between two drift directions.

\begin{decodeinlinetable}{0.70\textwidth}
  \centering
  \footnotesize
  \setlength{\tabcolsep}{3pt}
  \caption{\textbf{Inherent drift similarity across generation seeds.} Across seeds compares the drift directions of two seeds, and Seed vs.\ clean history is the baseline, as the clean history has no drift.}
  \label{tab:supp_seeds_drift}
  \begin{tabular*}{\linewidth}{@{\extracolsep{\fill}}l cc@{}}
    \toprule
     & Across seeds & Seed vs.\ clean history \\
    \midrule
    Drift similarity & 0.64 & 0.35 \\
    \bottomrule
  \end{tabular*}
\end{decodeinlinetable}

\suppressfloats[t]

As shown in \cref{tab:supp_seeds_simple}, although the rollouts start from the same clean first chunk, which also serves as the attention sink, the content similarity across seeds is still only $0.72$, and that between a seed and the real video is only $0.60$, showing that the natural motion differs across seeds.
As shown in \cref{tab:supp_seeds_drift}, the drift similarity between two seeds is much higher than that between a seed and the clean history, which has no drift, indicating that the drift is similar across seeds.

\begin{decodetable}[t]{0.70\textwidth}
  \centering
  \footnotesize
  \setlength{\tabcolsep}{3pt}
  \caption{\textbf{Content and drift similarity of the next
  chunks.} Only the latest chunk of the original history is replaced, with or without the re-denoising of OPSD-V. Both similarities are measured against the chunks that the student generates after 30\,s from its own history.}
  \label{tab:supp_swap_sim}
  \begin{tabular*}{\linewidth}{@{\extracolsep{\fill}}l cc@{}}
    \toprule
    History & Content similarity & Drift similarity \\
    \midrule
    Original & 0.58 & 0.35 \\
    \midrule
    Replacement & 0.96 & 0.87 \\
    Re-denoised replacement & 0.88 & 0.84 \\
    \bottomrule
  \end{tabular*}
\end{decodetable}

\begin{decodefigure}[!b]{0.90\textwidth}
  \centering
  \definecolor{saclean}{HTML}{5F5F5C}
\definecolor{sastud}{HTML}{EB6834}
\definecolor{sarede}{HTML}{1BAF7A}
\definecolor{sagrid}{HTML}{E4E3DF}
\begin{tikzpicture}
  \begin{axis}[
      ybar=2pt, bar width=17pt,
      scale only axis, width=0.85\linewidth, height=3.8cm,
      font=\small,
      xmin=0.5, xmax=4.5, xtick={1,2,3,4},
      xticklabels={{Sink},{Chunk $n{-}2$},{Chunk $n{-}1$},{Chunk $n$}},
      xticklabel style={font=\small},
      ymin=0, ymax=70, ytick={0,20,40,60},
      ylabel={Attention weight (\%)}, ylabel style={yshift=-3pt},
      axis lines=left, axis line style={draw=black!35, line width=0.4pt, -},
      tick style={draw=black!35, line width=0.4pt}, tick align=outside, tick pos=left, xtick style={draw=none},
      ymajorgrids, grid style={draw=sagrid, line width=0.4pt},
      clip=false,
      point meta=explicit symbolic, nodes near coords, nodes near coords style={font=\scriptsize, text=black},
      legend style={at={(0.5,1.04)}, anchor=south, legend columns=3, draw=none, fill=none, font=\scriptsize, inner sep=1.5pt, /tikz/every even column/.append style={column sep=7pt}},
      legend cell align=left, legend image code/.code={\fill[#1,draw=none] (0cm,-0.09cm) rectangle (0.26cm,0.11cm);},
    ]
    \addplot[fill=saclean, draw=none] coordinates {(1,13.85) [13.9] (2,11.82) [11.8] (3,22.74) [22.7] (4,51.59) [51.6]};
    \addlegendentry{Original}
    \addplot[fill=sastud, draw=none] coordinates {(1,9.64) [9.7] (2,5.33) [5.3] (3,30.89) [30.9] (4,54.13) [54.1]};
    \addlegendentry{Replacement}
    \addplot[fill=sarede, draw=none] coordinates {(1,9.84) [9.8] (2,5.46) [5.5] (3,31.03) [31.0] (4,53.67) [53.7]};
    \addlegendentry{Re-denoised replacement}
  \end{axis}
\end{tikzpicture}
  \caption{\textbf{Attention weights within its attention window.} The weights on the sink, the two latest clean chunks ($n{-}2$ and $n{-}1$) and the noisy chunk $n$ itself sum to $100\%$.}
  \label{fig:supp_swap_attn}
\end{decodefigure}

\subsection{The Most Recent History}
\label{sec:supp_swap}
As shown in the main paper, the next chunk predominantly follows the most recent history.
Here, we further quantify it under the exact teacher setting of OPSD-V~\cite{liu2026opsdv}.
As in its official implementation, the attention window of the teacher covers the attention sink and the two most recent chunks.
Specifically, for the 400 rollouts of \cref{sec:supp_cooccur}, the teacher takes the first 10\,s of the real video as its clean history (Original), and only its latest chunk is replaced by the student's chunk at 30\,s, either directly (Replacement) or after the one-step re-denoising of OPSD-V (Re-denoised replacement).
We then generate the next chunks from each history, and measure their content similarity and drift similarity to the chunks that the student generates after 30\,s from its own history, following \cref{sec:supp_cmap}.
As shown in \cref{tab:supp_swap_sim}, whether or not the replaced chunk is re-denoised, the next chunks are much closer in content to the chunks that the student generates after 30\,s.
Meanwhile, the drift is also largely preserved.
This further verifies that, although OPSD-V~\cite{liu2026opsdv} avoids the unpredictable content by letting the teacher share the most recent history of the student, the drift is also largely preserved in the teacher, which limits the potential of its privileged clean history.
We further compare the attention weights of the three variants within one attention window when generating the next chunk, as shown in \cref{fig:supp_swap_attn}.
An interesting phenomenon is that, once the latest chunk differs from the earlier ones, the model tends to put more weight on the latest chunk, presumably to keep the generated content continuous.

\subsection{High-Frequency Analysis of Grafted Histories}
\label{sec:supp_bands}
Here, we detail how the high-frequency analysis of \cref{tab:bands} in the main paper is computed.
For each sample, we take about 10\,s of the real video that start at an offset $T$, $\hist^{\mathrm{R}}(T)$, and the Self Forcing rollout at the same positions, $\hist^{\mathrm{S}}(T)$, and refer to them as a window.
Notably, the window of about 10\,s is much shorter than the training window of about 25\,s, which we adopt to make full use of the dense supervision brought by OPSD.
Therefore, without this bottleneck on the length of the real videos, we use 1{,}000 sample pairs in this analysis.
Specifically, we first split the real video $\hist^{\mathrm{R}}(T)$, the rollout $\hist^{\mathrm{S}}(T)$, and the grafted deviation $\hist^{\mathrm{S}}(T)-\hist^{\mathrm{R}}(T)$ into low- and high-frequency parts: for each latent frame $x$, the $5\times5$ box filter $\LP$ of the target projection gives the low-frequency part $\LP x$, and the residual $x-\LP x$ is the high-frequency part.
The high-frequency energy $E_{\mathrm{h}}$ is the sum of the squared values of the high-frequency part over a window.
For the real video, the high-frequency energy is stable: the energy of the window at $T$ divided by that of a window of the same length at its beginning has a median of $1.00$.
Thus, for the rollout, the increase of the high-frequency energy over the real video, $E_{\mathrm{h}}(\hist^{\mathrm{S}})-E_{\mathrm{h}}(\hist^{\mathrm{R}})$, is its drift.
For the grafted deviation $\hist^{\mathrm{S}}(T)-\hist^{\mathrm{R}}(T)$, we first compute the Pearson correlation between the high-frequency parts of $\hist^{\mathrm{S}}(T)$ and $\hist^{\mathrm{R}}(T)$, which has a median of $0.006$ over the windows.
Since the energies of uncorrelated signals add, the high-frequency energy of the deviation is then the sum of the energies of $\hist^{\mathrm{S}}(T)$ and $\hist^{\mathrm{R}}(T)$.
Accordingly, the high-frequency energy of the unrelated textures additionally introduced by the grafting is this sum minus the energy of the drift.
As a result, the drift accounts for about $16\%$ of the high-frequency energy of the deviation and the unrelated textures for about $84\%$.
To further verify our split into low and high frequencies, we replace the box filter with the more sophisticated spatio-temporal Gaussian low-pass of FreqForcing~\cite{li2026freqforcing} and obtain consistent results: the correlation is $0.016$ and the drift share is still $16\%$.

\subsection{Direct Supervision of High-Frequency Drift}
\label{sec:supp_hfdrift}
In \emph{Target Projection Supervision}, we filter out the high-frequency band of the teacher's target, since most of the high-frequency energy comes from the superposition of unrelated textures, which is unpredictable content for the student and harms the training.
To examine how much drift correction is lost by filtering it out, we further study how much of the high-frequency drift the student can remove when it is supervised directly.
Specifically, we train an additional student on histories that carry only the high-frequency drift.
To obtain the high-frequency drift alone during its online rollout, we perturb each chunk of $\hclean$ to the last noise level and re-denoise it in a single step, conditioned on either the clean history $\hclean$ or the rollout $\hist^{\mathrm{S}}(T)$.
Since the last denoising step mainly refines the details, this procedure preserves the content and introduces the drift predominantly in the high-frequency band.
We take the high-frequency band of the difference between the two results as the high-frequency drift and add it to $\hclean$ with the same grafting strength $\lambda$.

\begin{decodetable}[!ht]{0.70\textwidth}
  \centering
  \small
  \setlength{\tabcolsep}{2.7pt}
  \caption{\textbf{Remaining response to the high-frequency drift after training.} The response is the high-frequency gap between the student's prediction on the perturbed history and the teacher's prediction on the clean history, and each score is its value at the end of training divided by that at the beginning, where $100\%$ means that nothing is removed and $0\%$ that it is fully removed.}
  \label{tab:supp_hfdrift}
  \begin{tabular*}{\linewidth}{@{\extracolsep{\fill}}l cc@{}}
    \toprule
    Added to the history & High-frequency drift & Random noise \\
    \midrule
    Remaining response & 91\% & 85\% \\
    \bottomrule
  \end{tabular*}
\end{decodetable}

As a control, we additionally train a student with the same training scheme, except that random high-frequency noise of the same energy is added to its histories instead of the extracted high-frequency drift.
We then evaluate the two students at the beginning and at the end of training, with the high-frequency drift and the random noise added to their histories, respectively, to examine whether they learn to remove them.
The results are shown in \cref{tab:supp_hfdrift}.
After training, $91\%$ of the response to the high-frequency drift and $85\%$ of that to the random noise still remain, which indicates that the student has barely learned to remove the high-frequency drift.
Consistently, the rollouts of the two students contain the same amount of high-frequency drift.
Therefore, filtering out the high-frequency band of the teacher's target loses almost none of the achievable drift correction, and in this sense our \emph{Target Projection Supervision} is reasonable and nearly lossless.
The teacher supervises the low-frequency band while the high-frequency band keeps the prediction of the EMA teacher on the same history, which coincides with the principle of the recent work FreqForcing~\cite{li2026freqforcing}.

\section{Additional Experiments}
\label{sec:supp_addexp}

\begin{table*}[t]
  \centering
  \footnotesize
  \setlength{\tabcolsep}{4pt}
  \caption{\textbf{OPSD-V and Clean Forcing$^{\dagger}$ re-trained on our training videos} in the 240\,s setting, on Self Forcing. The best results are in \textbf{bold} and the second best are \underline{underlined}.}
  \label{tab:supp_ourdata}
  \begin{tabular*}{\linewidth}{@{\extracolsep{\fill}}l cccccc ccc@{}}
    \toprule
    & \multicolumn{6}{c}{VBench-Long \up} & \multicolumn{3}{c}{Drift metrics} \\
    \cmidrule(lr){2-7}\cmidrule(l){8-10}
    Method & Total & Subj. & Bkg. & Motion & Aes. & Img. & \makecell{Img.\\drift \down} & $\Delta E$ \down & \makecell{Sharp.\\4th min \up} \\
    \midrule
    Self Forcing~\cite{huang2025selfforcing} & 82.16 & 96.70 & 96.11 & 97.70 & 58.01 & 68.98 & 1.44 & 9.43 & \best{0.96} \\
    \dashedmidrule{10}
    \quad + Clean Forcing$^{\dagger}$~\cite{wang2026cleanforcing} & 73.30 & 94.63 & 95.77 & \second{98.37} & 42.37 & 40.87 & 2.60 & 41.08 & 0.24 \\
    \quad + Clean Forcing$^{\dagger}$, our videos & 74.17 & 92.67 & 95.01 & 97.35 & 44.44 & 49.98 & 7.83 & 23.95 & 0.45 \\
    \dashedmidrule{10}
    \quad + OPSD-V~\cite{liu2026opsdv} & 82.62 & 96.70 & 96.13 & 97.59 & \best{60.01} & 69.58 & \second{0.77} & 8.96 & 0.75 \\
    \quad + OPSD-V, our videos & \second{82.85} & \second{96.97} & \second{96.25} & 97.90 & \second{59.54} & \second{69.67} & 1.02 & \second{8.45} & 0.73 \\
    \dashedmidrule{10}
    \quad + \methodnew (ours) & \best{83.68} & \best{97.56} & \best{96.74} & \best{98.68} & 59.27 & \best{70.08} & \best{0.58} & \best{4.96} & \second{0.89} \\
    \bottomrule
  \end{tabular*}
\end{table*}

\subsection{Baselines Re-trained on Our Training Videos}
\label{sec:supp_ourdata}
In the main paper, the two baselines on Self Forcing, OPSD-V~\cite{liu2026opsdv} and Clean Forcing$^{\dagger}$~\cite{wang2026cleanforcing}, use their official released weights and inference configurations.
However, their training data are not publicly available.
To further verify that the success of \methodnew comes from the method itself rather than from the data, we re-train OPSD-V~\cite{liu2026opsdv} and Clean Forcing$^{\dagger}$~\cite{wang2026cleanforcing} on Self Forcing with their official code and settings on our training videos, as shown in \cref{tab:supp_ourdata}.
Despite slight improvements in the total score with our videos, the behavior of both baselines does not change: Clean Forcing$^{\dagger}$ still degrades the image quality severely, and OPSD-V still brings only limited gains over Self Forcing.
In contrast, \methodnew still outperforms both re-trained baselines in the total score and in all three drift metrics by a much larger margin, which shows that its gains come from the method itself.
\begin{table*}[!ht]
  \centering
  \footnotesize
  \caption{\textbf{Prompt switching in the 60\,s setting}. CLIP score of segment 1, of segment 6 and the mean of segments 2--6 with their own prompt. The best results of each base model are in \textbf{bold} and the second best are \underline{underlined}.}
  \label{tab:supp_pswitch}
  \setlength{\tabcolsep}{9.4pt}
  \begin{tabular*}{\linewidth}{@{\extracolsep{\fill}}l c ccc ccc@{}}
    \toprule
    & \multicolumn{1}{@{}c@{}}{VBench-Long \up} & \multicolumn{3}{c}{Drift metrics} & \multicolumn{3}{c}{CLIP score \up} \\
    \cmidrule{2-2}\cmidrule(lr){3-5}\cmidrule(l){6-8}
    Method & Total & \makecell{Img.\\drift \down} & $\Delta E$ \down & \makecell{Sharp.\\1st min \up} & Seg.\ 1 & Seg.\ 6 & Seg.\ 2--6 \\
    \midrule
    Self Forcing~\cite{huang2025selfforcing} & \second{83.39} & 0.23 & \second{8.53} & \best{0.89} & \second{29.62} & 26.52 & 27.55 \\
    \quad + Clean Forcing$^{\dagger}$ & 74.23 & 9.08 & 34.83 & 0.14 & 27.69 & 21.93 & 23.22 \\
    \quad + OPSD-V & 83.32 & \best{0.01} & 8.65 & 0.75 & 29.53 & \second{26.91} & \second{27.81} \\
    \quad + \methodnew (ours) & \best{84.29} & \second{0.14} & \best{4.81} & \second{0.86} & \best{29.66} & \best{27.86} & \best{28.30} \\
    \midrule
    LongLive~\cite{yang2025longlive} & \second{84.25} & $-$0.03 & 6.64 & \second{0.76} & \best{29.81} & 27.69 & 28.21 \\
    \quad + Clean Forcing$^{\dagger}$ & 79.94 & 0.99 & \best{2.67} & 0.23 & 29.57 & \best{28.16} & \best{28.72} \\
    \quad + OPSD-V & 83.98 & \second{$-$0.07} & 7.64 & 0.71 & 29.60 & 27.42 & 28.09 \\
    \quad + \methodnew (ours) & \best{84.54} & \best{$-$0.40} & \second{5.63} & \best{0.80} & \second{29.78} & \second{27.98} & \second{28.53} \\
    \bottomrule
  \end{tabular*}
\end{table*}

\subsection{Prompt Switching Experiment}
\label{sec:supp_pswitch}
AR video generation is interactive by nature, so we further evaluate \methodnew when the prompt changes during the rollout.
Following the interactive setting of LongLive~\cite{yang2025longlive}, each 60\,s video is generated from six successive prompts of 10\,s each.
The first prompt is one of the 120 prompts used in the main paper, and each following prompt extends the previous one with one new action or object, written by Qwen3.8-27B with the instruction of LongLive.
At each switch, all methods recompute the key-value cache with the new prompt, as in LongLive.
Besides the total score and the drift metrics of \cref{tab:main60}, we follow LongLive and report the CLIP score between each 10\,s segment and its own prompt, which measures whether the video follows the switched prompts.

As shown in \cref{tab:supp_pswitch}, in the prompt-switching experiment, \methodnew still achieves the best VBench-Long total score on both base models, with almost all the best drift metrics and the best or second-best CLIP scores.
Notably, the imaging-quality drift of \methodnew on LongLive is $-0.40$, which, by the definition in \cref{sec:supp_metrics}, means that the imaging quality of the later part of the video is even higher than that of its first $20\%$.
This experiment demonstrates that \methodnew mitigates the drift of long-horizon rollouts while remaining among the best in responding to the new prompts when the prompt switches.

\begin{table*}[t]
  \centering
  \footnotesize
  \setlength{\tabcolsep}{4.5pt}
  \caption{\textbf{\methodnew on SGF+} in the 240\,s setting. The better result of each column is in \textbf{bold}.}
  \label{tab:supp_sgfplus}
  \begin{tabular*}{\linewidth}{@{\extracolsep{\fill}}l cccccc ccc@{}}
    \toprule
     & \multicolumn{6}{c}{VBench-Long \up} & \multicolumn{3}{c}{Drift metrics} \\
    \cmidrule(lr){2-7}\cmidrule(l){8-10}
    Method & Total & Subj. & Bkg. & Motion & Aes. & Img. & \makecell{Img.\\drift \down} & $\Delta E$ \down & \makecell{Sharp.\\4th min \up} \\
    \midrule
    SGF+~\cite{su2026sgfplus} & 85.75 & 98.33 & 97.19 & 98.73 & \best{65.61} & 72.36 & 0.02 & 3.88 & \best{0.85} \\
    \quad + \methodnew (ours) & \best{85.85} & \best{98.37} & \best{97.24} & \best{98.80} & 65.58 & \best{72.56} & \best{$-$0.02} & \best{3.61} & 0.83 \\
    \bottomrule
  \end{tabular*}
\end{table*}

\subsection{Experiment on the SGF+ Backbone}
\label{sec:supp_sgfplus}
To further show that \methodnew brings a complementary gain on top of Forcing-based training, we apply it as post-training to SGF+~\cite{su2026sgfplus}, the state-of-the-art concurrent Forcing-based method.
Specifically, we use the same training setting as on Self Forcing, training one LoRA adapter for each of its two experts.
An interesting observation is that on strong base models such as LongLive and SGF+, three of the five VBench-Long dimensions are already above $96$, which leaves little room in the total score and makes the gain appear small.
The drift metrics give a clearer picture: \methodnew lowers the color drift by $27\%$ on LongLive (\cref{tab:main} in the main paper).
On SGF+, it lowers the color drift while most of the other metrics still improve slightly (\cref{tab:supp_sgfplus}), which verifies the effectiveness of \methodnew.
We further provide a qualitative comparison in \cref{fig:supp_sgfplus_qual}.
Compared with SGF+ itself, which generates implausible waves, an incorrect chair, and a drifting car window, \methodnew on top of it effectively corrects them.

\subsection{Training Cost}
\label{sec:supp_cost}
\Cref{tab:supp_cost} compares the training cost of \methodnew with that of the original Clean Forcing$^{*}$~\cite{wang2026cleanforcing}, which is trained from Wan2.1~\cite{wan2025}, of the two Forcing-based methods, Self Forcing~\cite{huang2025selfforcing} and SGF+~\cite{su2026sgfplus}, and of the other few-step post-training method, OPSD-V~\cite{liu2026opsdv}.
The costs of all methods are computed from the settings reported in their papers and counted in H100 GPU hours, where Clean Forcing$^{*}$ denotes an H100 estimate, as its paper uses a GB300 GPU.

\begin{decodeinlinetable}{0.90\textwidth}
  \centering
  \footnotesize
  \setlength{\tabcolsep}{3pt}
  \caption{\textbf{Training cost} in GPU hours, estimated from the setting reported in each paper.}
  \label{tab:supp_cost}
  \begin{tabular*}{\linewidth}{@{\extracolsep{\fill}}l ccccc@{}}
    \toprule
    Method & \makecell{Clean Forcing$^{*}$\\\cite{wang2026cleanforcing}} & \makecell{Self Forcing\\\cite{huang2025selfforcing}} & \makecell{SGF+\\\cite{su2026sgfplus}} & \makecell{OPSD-V\\\cite{liu2026opsdv}} & \makecell{\methodnew\\(ours)} \\
    \midrule
    GPU hours & 41\rlap{$^{*}$} & 96 & 159 & 220 & \textbf{27} \\
    \bottomrule
  \end{tabular*}
\end{decodeinlinetable}

\suppressfloats[t]

Notably, OPSD-V, as a post-training method, has an even higher training cost than the Forcing-based methods.
\methodnew achieves superior results with the lowest training cost.

\begin{decodefigure}[t]{\textwidth}
  \centering
  \input{img/fig_supp_sgfplus_qual}
  \caption{\textbf{Qualitative comparison on the SGF+ backbone.} Each example shows SGF+ (top) and + \methodnew (bottom) for the same prompt and seed at the times given below the frames. The boxes highlight the degraded regions of the SGF+ frames.}
  \label{fig:supp_sgfplus_qual}
\end{decodefigure}

\Needspace{4\baselineskip}
\section{Additional Ablation Studies}
\label{sec:supp_strict}

\begin{table}[ht]
  \centering
  \small
  \setlength{\tabcolsep}{3.2pt}
  \caption{\textbf{Comparison with other history construction methods} on the Self Forcing (SF) backbone in the 240\,s setting. Each row replaces the grafted drift of our setting with another perturbation of the history. SF (gray) is the reference baseline and is not ranked.}
  \label{tab:supp_perturb}
  \begin{tabular*}{\linewidth}{@{\extracolsep{\fill}}l cccc@{}}
    \toprule
    Setting & Total\up & \makecell{Img.\\drift\down} & $\Delta E$\down & \makecell{Sharp.\\4th min\up} \\
    \midrule
    \textcolor{black!55}{SF~\cite{huang2025selfforcing}} & \textcolor{black!55}{82.16} & \textcolor{black!55}{1.44} & \textcolor{black!55}{9.43} & \textcolor{black!55}{0.96} \\
    \midrule
    Gaussian noise & 81.98 & 1.94 & 9.58 & \second{0.93} \\
    SVI~\cite{li2025svi} & 82.31 & \second{1.47} & \second{9.15} & \best{0.94} \\
    Self-resampling~\cite{guo2025resampling} & \second{82.32} & 1.53 & 10.70 & 0.81 \\
    Drift Grafting (ours) & \best{83.68} & \best{0.58} & \best{4.96} & 0.89 \\
    \bottomrule
  \end{tabular*}
\end{table}

\subsection{Comparison with Other History Constructions}
\label{sec:supp_perturb}
As shown in the main paper, \emph{Drift Grafting} is the closest to the own rollout in inherent drift similarity, while staying close to the real video in content similarity.
Here, we further show the impact of the construction of the corrupted histories on the final performance.
As shown in \cref{tab:supp_perturb}, adding Gaussian noise does not help at all.
SVI~\cite{li2025svi} and Self-resampling~\cite{guo2025resampling} stay close to the real content and bring a slight improvement over Self Forcing in the total score, but they do not carry enough of the inherent drift of the model and thus do not help with the drift either.
These quantitative results further demonstrate the necessity of \emph{Drift Grafting} and the importance of decoupling the inherent drift from the unpredictable content in self-distillation training.

\subsection{Grafting Strength}
\label{sec:supp_sens}
The grafting strength $\lambda$ controls how much of the student's drift is added onto the clean history.
As shown in \cref{tab:supp_sens}, with a small $\lambda$, the grafted history carries too little drift for the student to learn the correction, and the color drift approaches that of Self Forcing.
With a large $\lambda$, the content of the clean history is diluted by the grafted deviation, so the target becomes harder to predict from the history, and the outputs become blurry.
$\lambda=0.5$ gives the best trade-off, with the lowest color drift and the highest sharpness at a total score on par with the best.

\begin{table}[!ht]
  \centering
  \small
  \setlength{\tabcolsep}{3.2pt}
  \caption{\textbf{Sensitivity to the grafting strength $\lambda$} on the Self Forcing (SF) backbone in the 240\,s setting. SF (gray) is the reference baseline and is not ranked.}
  \label{tab:supp_sens}
  \begin{tabular*}{\linewidth}{@{\extracolsep{\fill}}l cccc@{}}
    \toprule
    Setting & Total\up & \makecell{Img.\\drift\down} & $\Delta E$\down & \makecell{Sharp.\\4th min\up} \\
    \midrule
    \textcolor{black!55}{SF~\cite{huang2025selfforcing}} & \textcolor{black!55}{82.16} & \textcolor{black!55}{1.44} & \textcolor{black!55}{9.43} & \textcolor{black!55}{0.96} \\
    \midrule
    $\lambda=0.125$ & 82.57 & 0.84 & 8.94 & \second{0.87} \\
    $\lambda=0.25$ & 82.93 & \best{0.55} & 7.27 & 0.85 \\
    $\lambda=0.5$ (ours) & \second{83.68} & \second{0.58} & \best{4.96} & \best{0.89} \\
    $\lambda=0.75$ & \best{83.74} & 0.66 & \second{5.21} & 0.76 \\
    $\lambda=1$ & 82.99 & 0.86 & 6.08 & 0.60 \\
    \bottomrule
  \end{tabular*}
\end{table}

\subsection{Low-Pass Kernel Size}
\label{sec:supp_kernel}
The kernel size $k$ of the low-pass filter $\LP$ in \cref{eq:projection} decides the frequency band in which the teacher supervises the student.
As shown in \cref{tab:supp_kernel}, with $k=1$, which means no projection, the student regresses onto the full prediction of the teacher, including its unpredictable high-frequency details, and the outputs then become much blurrier, which verifies the necessity of the \emph{Target Projection Supervision}.
As $k$ increases excessively, less and less information of the teacher is supervised, and the performance drops slightly.
Note that all the settings with the projection outperform OPSD-V~\cite{liu2026opsdv} in the total score, and we choose $k=5$.

\begin{table}[!ht]
  \centering
  \small
  \setlength{\tabcolsep}{3.2pt}
  \caption{\textbf{Sensitivity to the low-pass kernel size $k$} on the Self Forcing (SF) backbone in the 240\,s setting. SF (gray) is the reference baseline and is not ranked.}
  \label{tab:supp_kernel}
  \begin{tabular*}{\linewidth}{@{\extracolsep{\fill}}l cccc@{}}
    \toprule
    Setting & Total\up & \makecell{Img.\\drift\down} & $\Delta E$\down & \makecell{Sharp.\\4th min\up} \\
    \midrule
    \textcolor{black!55}{SF~\cite{huang2025selfforcing}} & \textcolor{black!55}{82.16} & \textcolor{black!55}{1.44} & \textcolor{black!55}{9.43} & \textcolor{black!55}{0.96} \\
    \midrule
    $k=1$ (no proj.) & 82.53 & \best{0.17} & 6.42 & 0.53 \\
    $k=3$ & \second{83.47} & 0.87 & 5.88 & 0.83 \\
    $k=5$ (ours) & \best{83.68} & 0.58 & \best{4.96} & \best{0.89} \\
    $k=7$ & 83.32 & 0.64 & \second{5.19} & \second{0.87} \\
    $k=9$ & 83.25 & \second{0.57} & 5.80 & 0.80 \\
    \bottomrule
  \end{tabular*}
\end{table}

\subsection{Offset $T$ of the Training Data}
\label{sec:supp_offset}
Each training sample takes its drift from the student's rollout at an offset $T\in\{30,60,90,120\}$\,s.
\Cref{fig:supp_tdrift} reports the imaging-quality drift of the Self Forcing rollouts at each offset, measured here as the imaging quality of the first 4\,s minus that of the $L$ chunks generated from $T$, and averaged over the training samples.
In general, a larger $T$ indicates a more severe drift.
The 346 training videos provide 495 training samples, as a longer video is used at several offsets.
We neither carefully select the training samples nor carefully adjust these proportions, as the current proportions merely depend on the differences in video length, as a larger offset requires a longer video.

\par\addvspace{\intextsep}
\noindent\begin{minipage}{\textwidth}
  \centering
  \begin{decodeinlinefigure}{0.90\textwidth}
    \definecolor{tddrift}{HTML}{D9772F}
\definecolor{tdgrid}{HTML}{E4E3DF}
\begin{tikzpicture}
  \begin{axis}[scale only axis, width=0.80\linewidth, height=4.4cm, font=\small,
      xmin=15, xmax=135, xtick={30,60,90,120}, xlabel={Offset $T$ (s)}, xlabel style={font=\footnotesize, yshift=3pt},
      ymin=0, ymax=10, ytick={0,2,4,6,8,10}, ticklabel style={font=\footnotesize},
      ylabel={Imaging-quality drift}, ylabel style={font=\footnotesize, yshift=-4pt},
      axis lines=left, axis line style={draw=black!35, line width=0.4pt, -}, tick style={draw=black!35, line width=0.4pt},
      tick align=outside, tick pos=left, ymajorgrids, grid style={draw=tdgrid, line width=0.4pt}, clip=false,
    ]
    \addplot[color=tddrift, line width=0.9pt, no marks] coordinates {(30,3.830) (60,6.729) (90,7.852) (120,6.316)};
    \addplot[only marks, mark=*, mark size=4.24pt, color=tddrift, mark options={draw=white, line width=0.8pt}] coordinates {(30,3.830)};
    \node[anchor=south, font=\footnotesize, text=black!75, inner sep=0pt, yshift=7.24pt] at (axis cs:30,3.830) {19.8\%};
    \addplot[only marks, mark=*, mark size=6.50pt, color=tddrift, mark options={draw=white, line width=0.8pt}] coordinates {(60,6.729)};
    \node[anchor=south, font=\footnotesize, text=black!75, inner sep=0pt, yshift=9.50pt] at (axis cs:60,6.729) {46.5\%};
    \addplot[only marks, mark=*, mark size=4.54pt, color=tddrift, mark options={draw=white, line width=0.8pt}] coordinates {(90,7.852)};
    \node[anchor=south, font=\footnotesize, text=black!75, inner sep=0pt, yshift=7.54pt] at (axis cs:90,7.852) {22.6\%};
    \addplot[only marks, mark=*, mark size=3.18pt, color=tddrift, mark options={draw=white, line width=0.8pt}] coordinates {(120,6.316)};
    \node[anchor=south, font=\footnotesize, text=black!75, inner sep=0pt, yshift=6.18pt] at (axis cs:120,6.316) {11.1\%};
  \end{axis}
\end{tikzpicture}
  \end{decodeinlinefigure}
  \par
  \captionsetup{type=figure,skip=7pt}
\caption{\textbf{Drift at each offset $T$ of the training data.} The marker size indicates the share of the 495 training samples at each offset; they come from the 346 training videos, as a longer video is used at several offsets.}
\label{fig:supp_tdrift}
\end{minipage}
\par

\end{document}